%% file: main.tex
\documentclass[11pt]{article}

\input{preamble}
\input{metadata}

\begin{document}

\maketitle

\input{sections/00_abstract}

\input{sections/01_introduction}
\input{sections/02_related_work}
\input{sections/03_full_basis_tracking}
\input{sections/04_partial_and_lowrank}
\input{sections/05_scaling_and_frontier}

\input{sections/06_discussion_and_limitations}
\input{sections/07_conclusion}

\FloatBarrier
{\footnotesize
\setlength{\bibsep}{1.5pt}
\bibliographystyle{abbrvnat}
\bibliography{references}
}

\clearpage
\appendix
\input{sections/08_appendix}

\end{document}

%% file: preamble.tex
\usepackage[utf8]{inputenc}
\usepackage[T1]{fontenc}
\usepackage{lmodern}
\usepackage[margin=0.95in]{geometry}
\usepackage{microtype}
\usepackage{amsmath,amssymb,amsthm,mathtools}
\usepackage{booktabs}
\usepackage{array,tabularx}
\usepackage[skip=4pt]{caption}
\usepackage{placeins}
\usepackage{graphicx}
\usepackage{xcolor}
\usepackage{enumitem}
\usepackage{algorithm}
\usepackage{algpseudocode}
\usepackage[numbers,sort&compress]{natbib}
\usepackage[colorlinks=true,linkcolor=blue!60!black,citecolor=blue!60!black,urlcolor=blue!60!black]{hyperref}
\usepackage[nameinlink,capitalize,noabbrev]{cleveref}

\graphicspath{{figures/}}

\newtheorem{proposition}{Proposition}[section]
\newtheorem{lemma}[proposition]{Lemma}

\newcommand{\R}{\mathbb{R}}
\newcommand{\Ncal}{\mathcal{N}}
\newcommand{\KL}{D_{\mathrm{KL}}}
\newcommand{\tr}{\operatorname{tr}}
\newcommand{\diag}{\operatorname{diag}}
\newcommand{\sym}{\operatorname{sym}}

\newcommand{\poly}{\operatorname{polar}}
\newcommand{\Stiefel}{\mathrm{St}}
\newcommand{\opnorm}[1]{\left\|#1\right\|_2}
\newcommand{\fnorm}[1]{\left\|#1\right\|_F}

\newcommand{\preclog}{\prec_{\log}}

%% file: metadata.tex
\title{\textbf{Online Subspace Tracking for Kronecker Preconditioners:}\\
Partial-Refresh SOAP and Low-Rank Coupled KL-Shampoo}

\author{
  Ethan Smith\\
  \texttt{ethansmith2000@gmail.com}
}

\date{December 2026}

%% file: sections/00_abstract.tex
\begin{abstract}
Kronecker-factored optimizers such as SOAP and KL-Shampoo reach lower loss per token than AdamW on language models, but keeping the eigenbases of their Kronecker factors current becomes expensive as layers widen. Because the factors are running averages of gradient statistics and drift slowly, each refresh can start from the previous basis, as practical SOAP already does. We ask how far this reuse extends: from a full basis, to its leading eigenspace, to a low-rank sketch. SOAP keeps Adam's moments in the rotated basis, so every basis change must transport them; coupled KL-Shampoo keeps moments in parameter coordinates and uses the basis only to build whiteners. In FineWeb-Edu pretraining at 124M and 417M parameters, we first confirm the baseline: one-sided SOAP matches tuned two-sided SOAP within $0.003$ nats at 417M with $68\%$ fewer optimizer-state bytes and $6.5\times$ lower optimizer time. ProcrustesSOAP, which refreshes only a leading panel of the basis, holds that quality over the full run; its speed advantage appears at widths of 4096 and above, where our evidence is preliminary. Low-rank tracking on both axes degrades inside SOAP but works in coupled KL-Shampoo, where an identity-plus-low-rank whitener acts on every direction and no moments are transported. Coupled KL-Shampoo gives the lowest held-out loss at both scales ($0.056$--$0.057$ nats below AdamW), and its one-sided variant stays within $0.005$ nats of the dense method at both with $2.5\times$ fewer state bytes. SpikeFlat-KL, its low-rank variant with a factored second moment, stores no $d^2$ buffer. At 417M, rank 256 finishes $0.039$ nats below AdamW ($69\%$ of the dense method's gain) with less than half of FP32 AdamW's optimizer state and fewer bytes than BF16 AdamW, and rank 384 finishes within $0.002$ nats of tuned two-sided SOAP with $6.5\times$ fewer state bytes; exact state accounting puts rank 512 at 70B-parameter widths $35\%$ below BF16 AdamW.
\end{abstract}

%% file: sections/01_introduction.tex
\section{Introduction}
\label{sec:intro}

Kronecker-factored optimizers such as Shampoo~\citep{gupta2018shampoo,anil2020scalable}, KL-Shampoo~\citep{lin2025klshampoo}, and SOAP~\citep{vyas2024soap} reach lower validation loss per token than AdamW~\citep{loshchilov2017decoupled} on Transformer language models. Most of their extra memory and compute goes into keeping an eigenbasis of each Kronecker factor up to date, and that gets harder as layers widen: a dense factor on an axis of width $d$ costs $O(d^2)$ memory and $O(d^3)$ time to re-solve.

The factors are running averages of gradient statistics, so they change slowly, and the basis from the last refresh is a good starting point for the next. Practical SOAP already uses this: its QR refresh is one step of subspace iteration warm-started from the previous basis~\citep{vyas2024soap}. We call this \emph{warm-basis tracking}: start from the previous basis, multiply it by the current factor, and re-orthogonalize. This paper asks how far that reuse extends: \emph{how much of the basis needs updating at each refresh, and what must happen to the optimizer's moments when the basis moves?}

Three costs stand in the way of scaling the warm-started refresh:
\begin{enumerate}[leftmargin=1.5em,itemsep=1pt,topsep=3pt]
  \item \textbf{Full-width orthogonalization.} Each refresh orthogonalizes a full $d \times d$ basis per factor at $O(d^3)$ cost, one tensor at a time.
  \item \textbf{Quadratic factors on wide axes.} With SwiGLU widths $d_{\mathrm{ff}} \approx \frac{8}{3}\text{--}4\,d_{\mathrm{model}}$, two-sided factors store $O(d_{\mathrm{ff}}^2)$ elements per MLP projection.
  \item \textbf{Moment transport.} SOAP runs Adam in rotated coordinates, so every basis update must carry the moments into the new basis. A full refresh needs only a permutation; a partial or low-rank update needs more.
\end{enumerate}

\begin{figure}[t]
  \centering
  \includegraphics[width=\textwidth]{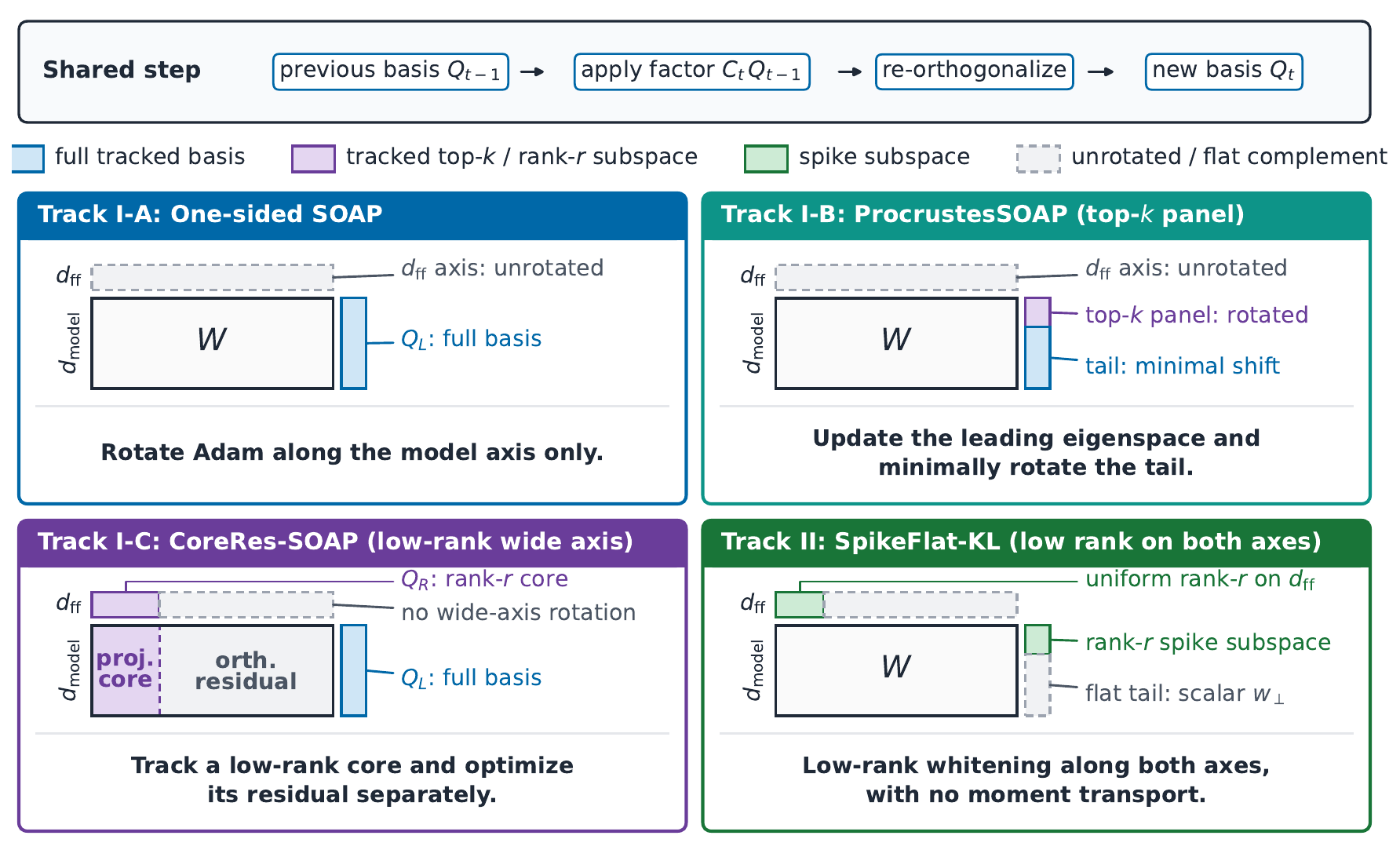}
  \caption{\textbf{One shared refresh, four ways to spend it, on a SwiGLU weight $W \in \R^{d_{\mathrm{model}} \times d_{\mathrm{ff}}}$.} Every method starts each refresh from the previous basis (top). Strips beside $W$ show which part of each axis is tracked. Track~I keeps moments in the rotated basis (SOAP); Track~II keeps them in the original parameter coordinates (coupled KL-Shampoo). Costs and transport rules are in \cref{tab:overview}.}
  \label{fig:overview}
\end{figure}

\paragraph{Two families that use the basis differently.}
We study two optimizer families (\cref{fig:overview}). \emph{SOAP} keeps Adam's moments in the rotated eigenbasis, which we call the \emph{rotated frame}. \emph{Coupled KL-Shampoo} keeps its moments in the original parameter coordinates, the \emph{world frame}, and uses the tracked basis only to build whitening matrices. Both refresh their bases with the same warm-started subspace iteration. They differ in what a basis change costs: SOAP must transport moments, and coupled KL-Shampoo has nothing to transport.

\paragraph{Findings and contributions.}
\begin{enumerate}[leftmargin=1.5em,itemsep=1pt,topsep=3pt]
  \item \textbf{A controlled SOAP baseline.} A stepwise 417M ablation with learning-rate controls confirms that one-sided SOAP~\citep{vyas2024soap}, in a batched mixed-precision implementation, matches tuned two-sided SOAP with $68\%$ fewer state bytes and $6.5\times$ lower optimizer time, and that its apparent gain in loss in the 4,000-step ablation is reproduced by raising two-sided SOAP's learning rate. It is the starting point for Track~I.
  \item \textbf{ProcrustesSOAP.} A top-$k$ panel refresh with minimal tail rotation and $O(mnk)$ moment transport holds one-sided SOAP's quality over 32,000 steps at 417M. Its speed advantage appears at widths of 4096 and above.
  \item \textbf{A diagnosis of low-rank SOAP.} CoreRes-SOAP stays within $0.003$ nats of two-sided SOAP with one compressed axis; with two it trails the one-axis version by $0.043$ nats at the best of five learning rates.
  \item \textbf{The narrow-axis factor is enough in coupled KL-Shampoo.} Dropping the wide-axis factor, as one-sided SOAP does, keeps held-out loss within $0.005$ nats of the dense method at 124M and 417M, and $0.051$--$0.057$ nats below AdamW, with $2.5\times$ fewer state bytes and $2.2$--$3.4\times$ lower optimizer time. Its state is $9.3$ bytes per matrix parameter, against $8.0$ for FP32 AdamW.
  \item \textbf{SpikeFlat-KL.} A low-rank coupled KL-Shampoo with a closed-form flat tail and a factored second moment, which stores no $d^2$ buffer. At 417M, rank 256 finishes $0.039$ nats below AdamW with $3.8$ bytes of optimizer state per matrix parameter, against $8.0$ for the FP32 AdamW we ran and $4.0$ for BF16 AdamW, and rank 384 finishes within $0.002$ nats of tuned two-sided SOAP with $6.5\times$ fewer state bytes. Against dense coupled KL-Shampoo the two ranks are $0.014$--$0.018$ nats behind with $5.1$--$6.2\times$ fewer state bytes ($69$--$75\%$ of its gain over AdamW).
\end{enumerate}

\paragraph{Why low rank works in one family and not the other.}
We attribute the contrast between low-rank SOAP and SpikeFlat-KL (findings 3 and 5) to the form of the low-rank operator. Low-rank SOAP on both axes is an additive split: a doubly-rotated core spanning $2.3$--$6.3\%$ of the matrix-space dimension gets SOAP's update, and every other direction gets plain Adam. The coupled KL-Shampoo whitener is multiplicative, an identity plus a low-rank correction, and acts on every direction; keeping moments in the world frame makes it cheap, because the basis can move without any transport. The two constructions differ in other respects as well, so this account is our interpretation and not an isolated effect (\cref{sec:limitations}).

%% file: sections/02_related_work.tex
\section{Background and Related Work}
\label{sec:related}

\paragraph{Kronecker preconditioning.}
Adam~\citep{kingma2014adam} and AdamW~\citep{loshchilov2017decoupled} rescale each coordinate by a running second moment, whereas full-matrix AdaGrad is intractable at neural-network widths. Shampoo~\citep{gupta2018shampoo,anil2020scalable,shi2023distributed} approximates it with uncoupled Gram factors $L_t$ and $R_t$ of the gradient and applies $L_t^{-1/4} G_t R_t^{-1/4}$. KL-Shampoo~\citep{lin2025klshampoo} instead minimizes a forward Gaussian KL divergence, which yields \emph{coupled} factors with inverse-square-root whiteners (\cref{sec:dense_kl}). Our Dense Coupled KL-Shampoo baseline implements this fixed point without Adam grafting and adds scale balancing and warm-started block orthogonalization. Online KL Shampoo~\citep{zhang2026okls} removes staleness in the dense regime by updating the factors and their inverse square roots at every step; SpikeFlat-KL addresses a different problem, the $O(d^2)$ memory and $O(d^3)$ compute of wide layers. Eschenhagen et al.~\citep{eschenhagen2025purifying} dissect Shampoo's empirical heuristics. Like EKFAC~\citep{george2018fast}, SOAP~\citep{vyas2024soap} tracks the eigenbases $Q_L, Q_R$ of $L_t, R_t$ and runs coordinate-wise Adam on the rotated gradient $Q_L^\top G_t Q_R$.

\paragraph{Streaming subspace tracking.}
Tracking a dominant eigenspace from a stream instead of re-solving it is classical in signal processing: Oja's rule~\citep{oja1982simplified} applies a stochastic Hebbian step plus renormalization, and PAST~\citep{yang1995projection} uses recursive least squares on a projection-approximation objective. We apply warm-started subspace iteration to the Kronecker gradient-covariance factors of SOAP and KL-Shampoo and pair each basis update with moment transport (Track~I) or with none (Track~II).

\paragraph{One-sided and dimension-asymmetric preconditioning.}
Vyas et al.~\citep{vyas2024soap} evaluate one-sided SOAP on the smaller dimension. Two unrelated 2026 methods share the acronym FOAM: Yu et al.~\citep{yu2026foam} propose an input-side-only SOAP variant with a factored rotated second moment, and Nam and Ahn~\citep{nam2026foam} adaptively damp stale Shampoo preconditioners. Pro-KLShampoo~\citep{sun2026proklshampoo} motivates spike-and-flat KL spectra by keeping a dense small-axis factor and compressing the wide axis via a projected KL problem.

\paragraph{Low-rank, subspace, and low-precision matrix optimizers.}
Adafactor~\citep{shazeer2018adafactor} compresses Adam's $O(mn)$ variance buffer to $O(m+n)$ row and column accumulators; SpikeFlat-KL uses this rank-one estimate in parameter coordinates. Sketchy~\citep{feinberg2023sketchy} compresses Shampoo factors with Frequent Directions plus an isotropic tail, and COSMOS~\citep{liu2025cosmos} combines adaptive updates on a tracked subspace with Muon-style orthogonalization on its complement. Unlike gradient-projection methods such as GaLore~\citep{zhao2024galore} and APOLLO~\citep{zhu2024apollo}, our low-rank methods apply full-rank parameter updates and compress only the preconditioner. On reduced precision, 4-bit Shampoo~\citep{wang2024fourbit} quantizes factor states, and Kalamkar et al.~\citep{kalamkar2019study} study BF16 training numerics.

\paragraph{SOAP basis reparametrization.}
Milligan et al.~\citep{milligan2026reparametrizing} independently study subspace reparametrization of the eigenbasis, partial basis updates, and BF16 storage for Shampoo and SOAP. Our work differs in five ways: (i)~a top-$k$ panel refresh aligned by a polar factor, with an acceptance test; (ii)~structured $O(mnk)$ transport of the second moment; (iii)~a 417M stepwise ablation with learning-rate controls at 4,000 steps and at full horizon; (iv)~dual-axis CoreRes-SOAP diagnostics across learning rates; and (v)~low-rank coupled KL whitening on both axes with a factored second moment.

\paragraph{PSGD, Muon, and fast orthogonalization.}
PSGD~\citep{li2018psgd} updates invertible whitening factors on a matrix group, whose conditioning grows with that of the curvature; an orthonormal basis keeps $\kappa(Q) = 1$ at the cost of periodic orthonormalization. Muon~\citep{jordan2024muon,liu2025muonscalable} applies polar iterations directly to momentum without second moments, which places it outside the two Kronecker-factored families compared here, and Dion~\citep{ahn2025dion} uses amortized low-rank orthonormalized updates with error feedback for distributed sharding. BCGS2~\citep{jalby1991stability} and shifted Cholesky-QR~\citep{fukaya2020shifted} orthogonalize tall matrices largely through matrix multiplications, and Polar Express~\citep{amsel2025polarexpress} computes polar factors with matrix multiplications only, pursuing the same goal as rational Halley/QDWH solvers~\citep{nakatsukasa2010qdwh}.
\FloatBarrier

%% file: sections/03_full_basis_tracking.tex
\section{Track I: Basis Tracking in SOAP}
\label{sec:track1_soap}

\begin{table}[t]
\centering
\footnotesize
\setlength{\tabcolsep}{4.0pt}
\renewcommand{\arraystretch}{1.22}
\caption{\textbf{Methods studied.} For an $m \times n$ matrix and a tracked axis of width $d$: $d_{\mathrm{cap}}$ is the largest axis that gets a basis, $k$ is the ProcrustesSOAP panel width, $r$ is the sketch rank, and $s = \min(d, r + 32)$ is the oversampled sketch width.}
\label{tab:overview}
\begin{tabularx}{\linewidth}{@{}
  >{\raggedright\arraybackslash}p{0.20\linewidth}
  >{\raggedright\arraybackslash}p{0.24\linewidth}
  >{\raggedright\arraybackslash}p{0.26\linewidth}
  >{\raggedright\arraybackslash}X@{}}
\toprule
Method & Tracked basis & Refresh and cost & Moment transport \\
\midrule
\multicolumn{4}{@{}l}{\textit{Track I: SOAP (moments in the rotated basis)}} \\
Two-sided and one-sided SOAP & Full $d \times d$ on each axis with $d \le d_{\mathrm{cap}}$ (one-sided: $d_{\mathrm{model}}$ only) & Block orthogonalization every 10 steps; $O(d^3)$ & Permutation or overlap $T \odot T$; $O(mn\,d_{\mathrm{model}})$ when one-sided \\
ProcrustesSOAP & Full $d \times d$; only the leading $k$ columns are refreshed & Panel refresh every 10 steps, $O(d^2 k)$; full reset every 50 steps & Rank-$k$ update of $M'$, diagonal-tail map for $V'$; $O(mnk)$ \\
CoreRes-SOAP & Full on $d_{\mathrm{model}}$; rank-$r$ sketch on $d_{\mathrm{ff}}$ & Thin orthogonalization of the sketch; $O(d_{\mathrm{ff}} s^2)$ & Core plus orthogonal residual; $O(mn(d_{\mathrm{model}} + s))$ \\
\midrule
\multicolumn{4}{@{}l}{\textit{Track II: coupled KL-Shampoo (moments in parameter coordinates)}} \\
Dense and one-sided Coupled KL-Shampoo & Full $d \times d$ on both axes (one-sided: $d_{\mathrm{model}}$ only) & Block orthogonalization every 5 steps; $O(d^3)$ & None \\
SpikeFlat-KL & Rank-$r$ sketch on both axes, plus a flat tail & Thin orthogonalization every 2 steps; $O(d s^2)$ per axis & None for moments; the sketch is re-expressed in $O(d s^2)$ \\
\bottomrule
\end{tabularx}
\end{table}

SOAP's public implementation already tracks a warm-started basis. We push this in three steps while the moments stay in the rotated basis: a full basis on fewer axes (\cref{sec:full_basis_impl}), a partial refresh (\cref{sec:procrustes}), and a low-rank basis (\cref{sec:coreres}). \Cref{tab:overview} summarizes all methods.

\subsection{The Shared Refresh: Warm-Started Subspace Iteration}
\label{sec:warm_basis}
For an $m \times n$ weight matrix $W$ with gradient $G_t$, SOAP~\citep{vyas2024soap} accumulates left and right gradient covariances $C_L \in \R^{m \times m}$ and $C_R \in \R^{n \times n}$, tracks their orthonormal eigenbases $Q_L$ and $Q_R$, and runs Adam on the rotated gradient:
\begin{equation}
  G'_t = Q_{L}^\top G_t Q_{R}, \qquad
  M'_t = \beta_1 M'_{t-1} + (1 - \beta_1) G'_t, \qquad
  V'_t = \beta_2 V'_{t-1} + (1 - \beta_2) (G'_t \odot G'_t).
\end{equation}
To refresh a basis $Q_{\mathrm{old}}$ against the current factor $C_t$, SOAP takes one step of subspace iteration warm-started from $Q_{\mathrm{old}}$:
\begin{equation}
  Z_t = C_t Q_{\mathrm{old}}, \qquad
  \pi = \operatorname{argsort}_{\downarrow}\!\big(\diag(Q_{\mathrm{old}}^\top Z_t)\big), \qquad
  Q_{\mathrm{new}} = \mathrm{QR}\!\big(Z_t[:, \pi]\big).
  \label{eq:subspace_iter}
\end{equation}
Because $C_t$ has changed little since the last refresh, one multiplication by $C_t$ pulls $Q_{\mathrm{old}}$ most of the way toward the current eigenvectors, and the sort keeps the columns ordered by estimated eigenvalue. The step handles large rotations and eigenvalue crossings without a step size. Every method in this paper uses it, on a full basis, a leading panel, or a thin sketch.

A cheaper alternative is a first-order tangent step $\tilde Q = Q_{\mathrm{old}}(I + A)$ with $A$ skew-symmetric, followed by a Newton--Schulz retraction. The one configuration we ran at 417M, a clamped step with one retraction used at every refresh in place of the orthogonalization, was $0.035$--$0.050$ nats worse inside one-sided SOAP in single-seed 4,000-step runs (\cref{tab:abl_tracking}, Part~B). It was not combined with periodic full refreshes, and one configuration does not rule the approach out.

\subsection{Full Tracking: Batched One-Sided SOAP}
\label{sec:full_basis_impl}

\paragraph{Dropping the wide factor.}
\emph{One-sided SOAP} sets $d_{\mathrm{cap}} = d_{\mathrm{model}}$: attention projections keep both bases, and MLP matrices keep a basis on the $d_{\mathrm{model}}$ axis and use $Q = I$ on the $d_{\mathrm{ff}}$ axis. This removes every $d_{\mathrm{ff}}^2$ buffer~\citep{vyas2024soap}.

\paragraph{Moment transport.}
Write $T_L = Q_{L,\mathrm{new}}^\top Q_{L,\mathrm{old}}$ and $T_R = Q_{R,\mathrm{new}}^\top Q_{R,\mathrm{old}}$. The public implementation keeps the first moment in parameter coordinates and permutes $V'$ by $\pi$. Ours keeps $M'$ rotated, $M'_{\mathrm{new}} = T_L M'_{\mathrm{old}} T_R^\top$, and moves $V'$ either by the same permutation or by the overlap map
\begin{equation}
  V'_{\mathrm{new}} = (T_L \odot T_L)\, V'_{\mathrm{old}}\, (T_R \odot T_R)^\top .
  \label{eq:dense_transport}
\end{equation}
With a full basis refreshed every 10 steps the two give the same loss (\cref{sec:causal_ladder}); the overlap form is the one that extends to partial refreshes (\cref{sec:procrustes}).

\begin{figure}[t]
  \centering
  \includegraphics[width=0.84\textwidth]{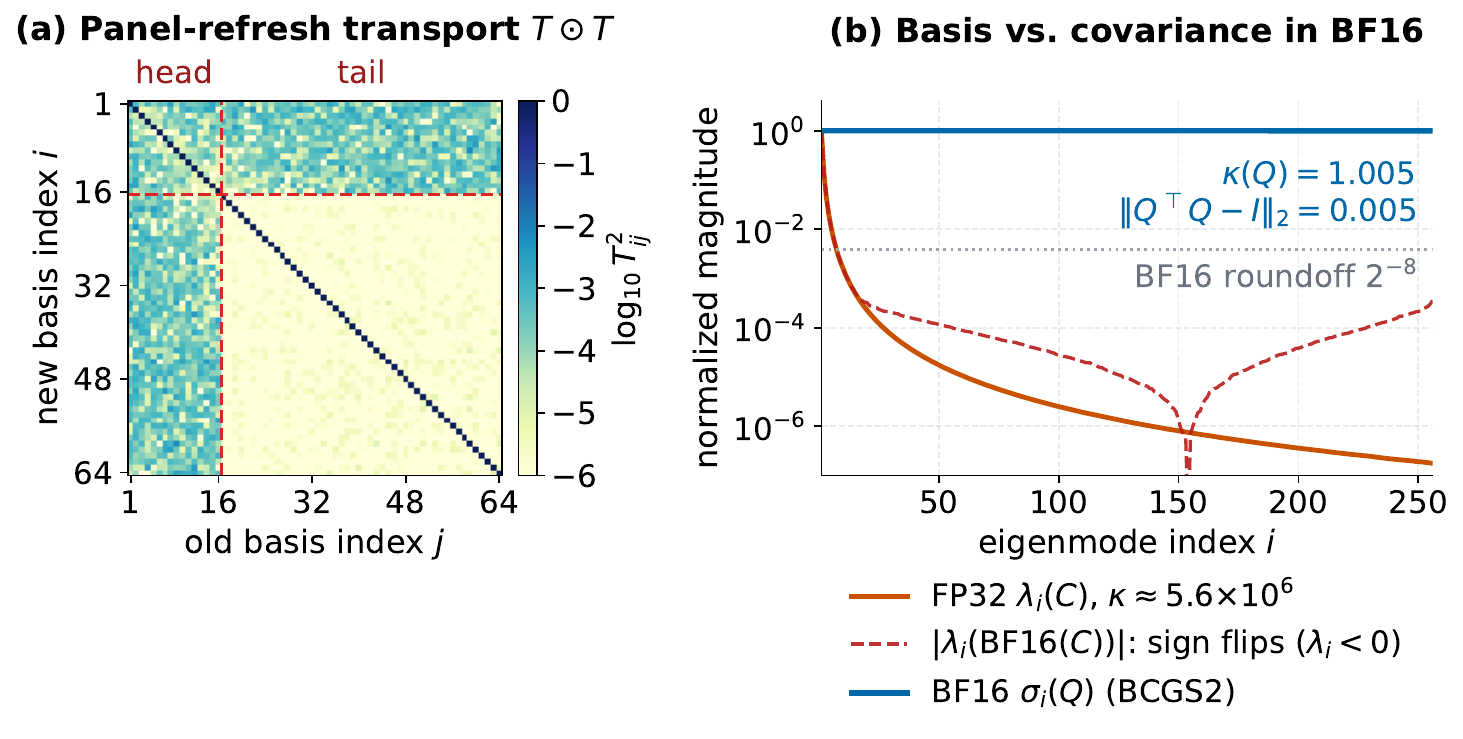}
  \caption{\textbf{Two numerical checks on synthetic matrices.} (a)~Squared overlap $T \odot T$ between the old and new basis after one ProcrustesSOAP panel refresh ($d=64$, $k=16$). The tail block is diagonal to within $1.1 \times 10^{-5}$, which is why $V'$ can be transported in $O(mnk)$. (b)~A covariance with condition number $5.6 \times 10^{6}$ ($d=256$) loses its small eigenvalues when rounded to BF16, while its orthonormal basis stored in BF16 keeps $\kappa(Q) = 1.005$.}
  \label{fig:mech_soap}
\end{figure}

\paragraph{Batching and precision.}
Instead of Householder QR on one tensor at a time, we orthogonalize same-shape layers as one batch with block Gram--Schmidt~\citep{jalby1991stability} and shifted Cholesky-QR~\citep{fukaya2020shifted}, and redo the rare failures with Householder QR. Covariances stay in FP32, while bases and moments are stored in BF16~\citep{kalamkar2019study}: rounding destroys the small eigenvalues of an ill-conditioned covariance, but an orthonormal basis has all singular values equal to one (\cref{fig:mech_soap}b). Details are in \cref{app:batched}. We regard both as implementation work that makes the SOAP baselines fair, not as an algorithmic contribution.

\subsection{Partial Tracking: ProcrustesSOAP}
\label{sec:procrustes}

\begin{algorithm}[t]
\caption{ProcrustesSOAP panel refresh on one axis}
\label{alg:procrustes}
\small
\begin{algorithmic}[1]
\Require Factor $C_t \in \R^{d\times d}$, basis $Q_{\mathrm{old}}$, rotated moments $(M', V')$, panel width $k$
\State Sort columns by $\alpha_i = \sum_j V'_{ij}$ and split at $k$ into head and tail: $[Q_1, Q_2]$, $(M'_1, M'_2)$, $(V'_1, V'_2)$
\State $U_1 \gets \operatorname{CholeskyQR}(C_t Q_1)$ \Comment{refresh the leading panel}
\State $M_o \gets Q_1^\top U_1$;\quad $R_p \gets \poly(M_o)$;\quad $S_0 \gets R_p^\top M_o$ \Comment{align it with the old panel}
\State $X \gets Q_2^\top U_1$;\quad $W_1 \gets X \big(I_k + \sym(S_0)\big)^{-1}$
\State $Q_{2,\mathrm{new}} \gets Q_2 - (U_1 + Q_1 R_p) W_1^\top$;\quad $Q_{\mathrm{new}} \gets [U_1, Q_{2,\mathrm{new}}]$ \Comment{minimal tail rotation}
\State $M'_{1,\mathrm{new}} \gets M_o^\top M'_1 + X^\top M'_2$;\quad $M'_{2,\mathrm{new}} \gets M'_2 - W_1(M'_{1,\mathrm{new}} + R_p^\top M'_1)$ \Comment{$O(mnk)$ transport}
\State $V'_{1,\mathrm{new}} \gets (M_o^\top)^{\odot 2} V'_1 + T_{12}^{\odot 2} V'_2$;\quad $V'_{2,\mathrm{new}} \gets T_{21}^{\odot 2} V'_1 + d_{\mathrm{tail}} \odot V'_2$
\Statex \hspace{\algorithmicindent} with $T_{12} = X^\top$, $T_{21} = -X R_p^\top$, and $d_{\mathrm{tail},j} = \max(0,\, 1 - \|X_{j,:}\|_2^2)$
\State If the acceptance test fails, keep $(Q_{\mathrm{old}}, M', V')$ unchanged \Comment{\cref{app:procrustes_details}}
\end{algorithmic}
\end{algorithm}

One-sided SOAP still refreshes a full $d_{\mathrm{model}} \times d_{\mathrm{model}}$ basis at $O(d_{\mathrm{model}}^3)$ cost, which dominates optimizer time once $d_{\mathrm{model}} \ge 4096$ (\cref{tab:systems_mem}). When the factor's spectrum is heavy-tailed, most of the rotation between refreshes happens in the leading eigenspace. \emph{ProcrustesSOAP} therefore refreshes only a leading panel $Q_1 \in \R^{d \times k}$ with $k = d/8$ every 10 steps, at $O(d^2 k)$ cost, moves the tail $Q_2 \in \R^{d \times (d-k)}$ only as much as orthogonality requires, and resets with a full refresh every 50 steps. \Cref{alg:procrustes} lists one panel refresh; its three parts are:
\begin{enumerate}[leftmargin=1.5em,itemsep=2pt,topsep=3pt]
  \item \textbf{Refresh the leading panel.} Order the columns of $Q_{\mathrm{old}} = [Q_1, Q_2]$ by the row sums $\alpha_i = \sum_j V'_{ij}$, form $Z_1 = C_t Q_1$, and orthonormalize it with Cholesky-QR in FP32 to get $U_1 \in \Stiefel(d, k)$. The score is free and approximates a Rayleigh quotient: $\sum_j (G'_{t,ij})^2 = q_{L,i}^\top G_t G_t^\top q_{L,i}$ whenever $Q_R$ is orthogonal, and $V'$ is a running average of those squares.
  \item \textbf{Align the panel and complete the tail.} Among orthonormal bases of $\operatorname{col}(U_1)$, the one closest to $Q_1$ solves an orthogonal Procrustes problem whose solution is the polar factor $R_p = \poly(M_o)$ of the overlap $M_o = Q_1^\top U_1$. With $S_0 = R_p^\top M_o$ and $X = Q_2^\top U_1 \in \R^{(d-k) \times k}$,
  \begin{equation}
  \begin{aligned}
    W_1 &= X \big(I_k + \sym(S_0)\big)^{-1}, &
    P_c &= U_1 + Q_1 R_p, \\
    Q_{2,\mathrm{new}} &= Q_2 - P_c W_1^\top, &
    Q_{\mathrm{new}} &= [U_1, Q_{2,\mathrm{new}}].
  \end{aligned}
  \end{equation}
  In exact arithmetic with $S_0$ symmetric positive semidefinite, $U_1^\top Q_{2,\mathrm{new}} = 0$ and $Q_{2,\mathrm{new}}^\top Q_{2,\mathrm{new}} = I_{d-k}$.
  \item \textbf{Transport the moments in $O(mnk)$.} $M'$ follows the rank-$k$ change in the basis. $V'$ uses the exact squared overlaps for the head and cross blocks, $T_{12} = X^\top$ and $T_{21} = -X R_p^\top$, and a diagonal map $d_{\mathrm{tail},j} = \max(0, 1 - \|X_{j,:}\|_2^2)$ for the tail, which conserves total mass (\cref{fig:mech_soap}a):
  \begin{equation}
    V'_{2,\mathrm{new}} = d_{\mathrm{tail}} \odot V'_{2,\mathrm{old}} + (T_{21} \odot T_{21})\, V'_{1,\mathrm{old}}.
  \end{equation}
\end{enumerate}

\paragraph{Computing the polar factor.}
In the first 1,000 steps of a 124M run, the median singular value of the overlap $M_o$ is $0.995$, but about $1\%$ of refreshes contain singular values below $0.1$, as small as $3\times 10^{-4}$; these come from rounding in the refresh arithmetic and not from the subspaces (\cref{app:procrustes_details}). A polar iteration has to bring every singular value to one, and Newton--Schulz with fixed coefficients needs many more steps for values this small. We therefore compute $R_p$ in FP32 with eight steps of Polar Express~\citep{amsel2025polarexpress}, whose coefficients change from step to step. QDWH~\citep{nakatsukasa2010qdwh} or an SVD would serve the same purpose; Polar Express needs only matrix multiplications. In a 4,000-step check with the panel product in strict FP32, five steps were enough (\cref{tab:abl_tracking}). We accept a panel update only if $\frac{1}{2}\fnorm{S_0 - S_0^\top} < 10^{-2}$, which bounds $\opnorm{U_1^\top Q_{2,\mathrm{new}}}$; a rejected matrix keeps its old basis and moments until the next reset. Fewer than $0.03\%$ of panel updates were rejected in the 417M runs (\cref{app:procrustes_details}).

\subsection{Low-Rank Tracking Inside SOAP: CoreRes-SOAP}
\label{sec:coreres}

ProcrustesSOAP still stores a dense $d_{\mathrm{model}} \times d_{\mathrm{model}}$ factor. \emph{CoreRes-SOAP} tests whether SOAP can keep only $O(dr)$ per factor. It tracks a thin basis $Q \in \Stiefel(d, s)$ with $s = \min(d, r + 32)$ and a running sketch $Y_t \in \R^{d \times s}$ that approximates $C_t Q$. A refresh sorts the columns by $q_i^\top y_i$, orthonormalizes the sketch to get $U$, and re-expresses the sketch in the new basis, $Y_{\mathrm{new}} = \mathcal{T}_Y(Y) = Y (Q^\top U)$.

\begin{lemma}[One-step sketch transport residual]
\label{lem:transport}
Let $Q, U \in \Stiefel(d, s)$ have largest principal angle $\theta_{\max}$, and suppose $Y = C Q + E$ for any $C \in \R^{d \times d}$ and $E \in \R^{d \times s}$. Then
\begin{equation}
  \opnorm{Y Q^\top U - C U} \le \opnorm{E} + \opnorm{C (I_d - Q Q^\top)} \sin \theta_{\max}.
\end{equation}
\end{lemma}
\noindent The proof is a triangle inequality (\cref{app:proofs}). When $Q$ spans the top-$s$ eigenspace, the error scales with $\lambda_{s+1}$ and not with $\lambda_1$. The bound covers one refresh and ignores accumulation and rounding.

\paragraph{One compressed axis.}
In \emph{hybrid} CoreRes-SOAP the $d_{\mathrm{model}}$ axis keeps a full basis and the $d_{\mathrm{ff}}$ axis uses the thin sketch. Rotated Adam runs on a projected $d_{\mathrm{model}} \times r$ core and a second Adam on the residual orthogonal to the sketch (\cref{app:mem_formulas}). Every direction of $W$ is still rotated along the $d_{\mathrm{model}}$ axis, and the method finishes within $0.003$ nats of tuned two-sided SOAP at 417M (\cref{tab:417m}).

\paragraph{Two compressed axes.}
Removing the $d_{\mathrm{model}}^2$ buffers as well requires a sketch on both axes. The doubly-rotated core then spans $r_L r_R$ of the $mn$ dimensions of matrix space, which is $2.3\%$ for 417M MLP matrices and $6.3\%$ for attention matrices at $r = 384$; every other direction gets plain Adam in parameter coordinates. This \emph{dual-axis} variant is $0.043$--$0.085$ nats worse than the hybrid across five learning rates (\cref{sec:causal_ladder}). The split is additive, SOAP inside the core and Adam outside it. Track~II instead applies a low-rank operator multiplicatively, so that every direction is whitened.

%% file: sections/04_partial_and_lowrank.tex
\section{Track II: Basis Tracking in Coupled KL-Shampoo}
\label{sec:track2_kl}

Coupled KL-Shampoo keeps its momentum in the original parameter coordinates and uses each tracked basis only to build a whitening matrix. A basis change therefore needs no moment transport, and a low-rank basis can still act on every direction, because the whitener can be written as a scaled identity plus a low-rank correction. We describe the full-rank method (\cref{sec:dense_kl}) and then compress both of its factors (\cref{sec:spikeflat}).

\subsection{Dense Coupled KL-Shampoo}
\label{sec:dense_kl}
KL-Shampoo~\citep{lin2025klshampoo} fits a Kronecker-factored Gaussian to the gradient distribution by minimizing a forward KL divergence. The resulting factors are coupled: each one is accumulated from gradients that have already been whitened on the opposite side,
\begin{equation}
  C_L \leftarrow \beta_C C_L + \frac{1-\beta_C}{n} (G_t P_R)(G_t P_R)^\top, \qquad
  C_R \leftarrow \beta_C C_R + \frac{1-\beta_C}{m} (P_L G_t)^\top (P_L G_t),
\end{equation}
with whiteners $P_L = (\hat C_L + \delta_L I)^{-1/2}$ and $P_R = (\hat C_R + \delta_R I)^{-1/2}$, where $\hat C$ is the bias-corrected factor and $\delta$ is a ridge equal to $10^{-3}$ of its mean eigenvalue.

\paragraph{Coupled versus uncoupled factors.}
Uncoupled Shampoo applies $L^{-1/4} G R^{-1/4}$ and is usually rescaled to Adam's update norm (grafting). Coupled factors divide out the variance of the opposite axis, so $-1/2$ powers whiten both axes directly and no grafting is needed.

\paragraph{Scale balancing.}
The pair $(C_L, C_R)$ is determined only up to a scalar, since $(c\,C_L,\, C_R / c)$ gives the same Kronecker product, and a drifting scalar changes the effective ridge on each side. Before each refresh we compute $\gamma = \sqrt{(\tr(C_L)/m)/(\tr(C_R)/n)}$, divide $C_L$ by $\gamma$, and multiply $C_R$ by $\gamma$.

\paragraph{Implementation.}
Bases are refreshed every 5 steps with the batched orthogonalization of \cref{sec:full_basis_impl}. The only stored moment is a BF16 momentum $M_t$ in parameter coordinates, and each matrix's update is capped at unit RMS. A one-sided variant sets $P = I$ on the $d_{\mathrm{ff}}$ axis of the MLP matrices, which reduces 417M state from $9.08\times$ to $3.75\times$ elements per matrix parameter. Their remaining factor then accumulates the unwhitened $G_t G_t^\top / n$ (or $G_t^\top G_t / m$) and keeps its $-1/2$ power and the RMS cap, with no scale balancing; attention projections keep both coupled factors. Because no moments live in the rotated basis, the panel refresh of \cref{sec:procrustes} would carry over to these bases without its transport step; we have not run that combination.

\begin{figure}[t]
  \centering
  \begin{minipage}[c]{0.50\textwidth}
    \includegraphics[width=\linewidth]{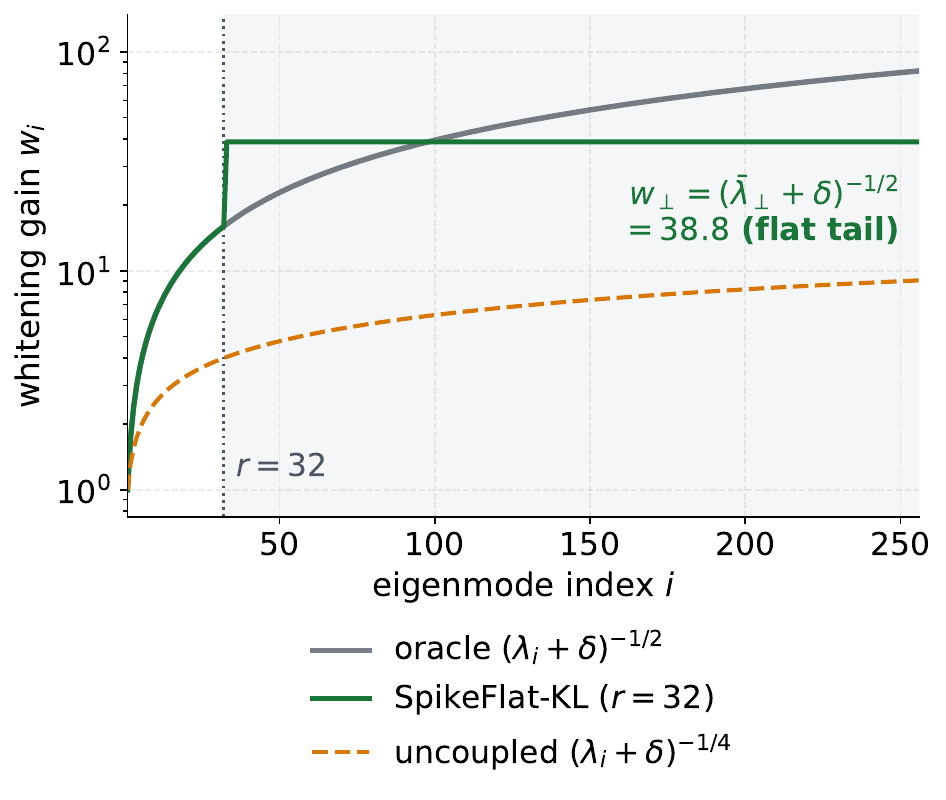}
  \end{minipage}\hfill
  \begin{minipage}[c]{0.45\textwidth}
  \caption{\textbf{The SpikeFlat-KL whitener on a synthetic spectrum ($d=256$, $r=32$).} Gains on the $r$ tracked directions match the exact $(\lambda_i + \delta)^{-1/2}$ to about $10^{-6}$ relative error; every other direction gets the flat gain $w_\perp$. An uncoupled $-1/4$ power is shown for comparison.}
  \label{fig:mech_kl}
  \end{minipage}
\end{figure}

\subsection{Low-Rank Tracking on Both Axes: SpikeFlat-KL}
\label{sec:spikeflat}
\emph{SpikeFlat-KL} replaces both dense factors with thin sketches $(Y_L, Q_L)$ and $(Y_R, Q_R)$ of the kind used in CoreRes-SOAP, where $Q_L \in \Stiefel(m, s_L)$ and $Q_R \in \Stiefel(n, s_R)$. One rank rule applies to every matrix: an axis of width $d$ gets rank $r_d = \min(r_{\mathrm{cap}}, \operatorname{round}(\rho d), \lfloor d/2 \rfloor)$ and sketch width $s_d = \min(d, r_d + 32)$. The sketches and two scalar traces accumulate the coupled statistics in $O(mnr)$ per step:
\begin{align}
  Y_L &\leftarrow \beta_C Y_L + \frac{1-\beta_C}{n} (H_t P_R)(H_t P_R)^\top Q_L, &
  \widehat{\tr}_L &\leftarrow \beta_C \widehat{\tr}_L + \frac{1-\beta_C}{n} \fnorm{H_t P_R}^2, \label{eq:sketch_L} \\
  Y_R &\leftarrow \beta_C Y_R + \frac{1-\beta_C}{m} (P_L H_t)^\top(P_L H_t) Q_R, &
  \widehat{\tr}_R &\leftarrow \beta_C \widehat{\tr}_R + \frac{1-\beta_C}{m} \fnorm{P_L H_t}^2, \label{eq:sketch_R}
\end{align}
where $H_t$ is the gradient, optionally pre-scaled by a diagonal second moment (defined below). A refresh, every 2 steps after a short warmup, balances the two traces as in \cref{sec:dense_kl}, orthonormalizes each sketch, and re-expresses it in the new basis (\cref{lem:transport}). The directions outside the sketch share one eigenvalue, chosen to minimize the same forward KL divergence~\citep{tipping1999ppca,sun2026proklshampoo}:

\begin{proposition}[Forward-KL optimal isotropic tail, adapted from PPCA]
\label{prop:ppca}
For $C \succ 0$, fixed $Q \in \Stiefel(d, r)$ with $r < d$, and diagonal $\Lambda_r \succ 0$, minimizing $\KL(\Ncal(0, C) \,\|\, \Ncal(0, \hat{C}(\bar\lambda)))$ over $\hat{C}(\bar\lambda) = Q \Lambda_r Q^\top + \bar\lambda\, (I_d - Q Q^\top)$, $\bar\lambda > 0$, yields the unique optimum $\bar{\lambda}_\perp^\star = \tr((I_d - Q Q^\top) C)/(d - r)$ and $\Lambda_{r,ii}^\star = q_i^\top C q_i$.
\end{proposition}

\begin{algorithm}[t]
\caption{SpikeFlat-KL step for one matrix, with the default factored second moment}
\label{alg:spikeflat}
\small
\begin{algorithmic}[1]
\Require Gradient $G_t$, momentum $M_{t-1}$, second moments $(v_{\mathrm{row}}, v_{\mathrm{col}})$, whiteners $(P_L, P_R)$, and for each side a sketch, basis, and trace $(Y, Q, \widehat{\tr})$
\State Update $M_t$, $v_{\mathrm{row}}$, $v_{\mathrm{col}}$ as running averages and bias-correct them
\State $H_v \gets (\sqrt{\hat V_t} + \epsilon)^{-1/2}$;\quad $H_t \gets H_v^{\odot 2} \odot G_t$ \Comment{second-moment scaling, \cref{eq:factored_v}}
\State $U_t \gets H_v \odot [P_L (H_v \odot \hat M_t) P_R]$;\quad cap its RMS and apply it with weight decay \Comment{\cref{eq:sf_update}}
\State Update $(Y_L, \widehat{\tr}_L)$ and $(Y_R, \widehat{\tr}_R)$ from $H_t P_R$ and $P_L H_t$ \Comment{$O(mnr)$, \cref{eq:sketch_L,eq:sketch_R}}
\If{refresh step} \Comment{every 2 steps after a short warmup}
  \State Balance the two traces by $\gamma$ \Comment{\cref{sec:dense_kl}}
  \For{each side}
    \State Sort columns by $q_i^\top y_i$;\quad $U \gets \operatorname{CholeskyQR}(Y)$;\quad $Y \gets Y (Q^\top U)$;\quad $Q \gets U$
    \State Recompute $w_i$, $w_\perp$, and the whitener $P$ \Comment{\cref{eq:woodbury}}
  \EndFor
\EndIf
\end{algorithmic}
\end{algorithm}

\paragraph{Identity-plus-low-rank whiteners.}
From the refreshed sketch, SpikeFlat-KL computes $r$ leading eigenvalue estimates $\ell_i$, a tail level $\bar\lambda_\perp$, and a ridge $\delta$, all in FP32 and with bias correction $b_C = 1 - \beta_C^t$:
\begin{align}
  \ell_i &= \frac{[q_i^\top y_i]_+}{b_C}, &
  \bar\lambda_\perp &= \frac{[\widehat{\tr}/b_C - \sum_{i=1}^r \ell_i]_+}{d - r}, &
  \delta &= 10^{-3} \frac{\widehat{\tr}/b_C}{d} + 10^{-12}, \\
  w_\perp &= (\bar\lambda_\perp + \delta)^{-1/2}, &
  w_i &= (\max(\ell_i, \bar\lambda_\perp) + \delta)^{-1/2}, &
  P &= w_\perp I_d + Q \diag(w_i - w_\perp) Q^\top.
  \label{eq:woodbury}
\end{align}
$P$ scales every direction by $w_\perp$ and corrects the $r$ tracked directions, so it is full rank although only a $d \times r$ basis is stored (\cref{fig:mech_kl}). It is applied as $P X = w_\perp X + Q\,[\diag(w_i - w_\perp)(Q^\top X)]$ in $O(mnr)$. The clamps and the ridge keep $P$ positive definite at the price of small departures from the optimum in \cref{prop:ppca}.

\paragraph{Factored second moment.}
The whitener can be wrapped in a diagonal second moment in three ways: none (\emph{Zero-$V$}); a dense BF16 $V_t$, which adds one full $mn$ buffer (\emph{Dense-$V$}); or our default, \emph{Factored-$V$}, which follows Adafactor~\citep{shazeer2018adafactor} and stores only row and column mean squares $v_{\mathrm{row}} \in \R^m$ and $v_{\mathrm{col}} \in \R^n$. With bias-corrected $\hat v_{\mathrm{row}}$ and $\hat v_{\mathrm{col}}$, the rank-one variance estimate and the scaling built from it are
\begin{equation}
  \hat V_t = \frac{\hat v_{\mathrm{row}}\, \hat v_{\mathrm{col}}^\top}{\operatorname{mean}(\hat v_{\mathrm{row}})}, \qquad
  H_v = \big(\sqrt{\hat V_t} + \epsilon\big)^{-1/2}, \qquad
  H_t = H_v^{\odot 2} \odot G_t .
  \label{eq:factored_v}
\end{equation}
$H_t$ feeds the sketches, and $H_v$ is applied on both sides of the whitener before the RMS cap and decoupled weight decay:
\begin{equation}
\begin{aligned}
  U_t &= H_v \odot \Big[ P_L \big(H_v \odot \hat M_t\big) P_R \Big], \qquad
  \tilde{U}_t = U_t \cdot \min\!\Big(1,\, \frac{\tau_{\mathrm{rms}}}{\operatorname{RMS}(U_t)}\Big), \\
  W_t &= (W_{t-1} - \eta\, \tilde{U}_t)(1 - \eta \lambda_{\mathrm{wd}}).
\end{aligned}
  \label{eq:sf_update}
\end{equation}
Before the cap, the update is a symmetric positive definite linear map of $\hat M_t$. Its determinant equals, and its condition number does not exceed, that of the inverse square root of the curvature implied by composing the two preconditioners (\cref{prop:sandwich} in \cref{app:proofs}); this does not by itself imply descent on $G_t$ or after capping.

\noindent \Cref{alg:spikeflat} gives the order of operations, and \cref{app:hparams} describes the initialization at step~1.

%% file: sections/05_scaling_and_frontier.tex
\section{Empirical Study}
\label{sec:experiments}

\subsection{Experimental Setup}
\label{sec:setup}
\paragraph{Models, data, and splits.}
All runs train GPT-style Transformers on FineWeb-Edu 10BT~\citep{penedo2024fineweb} at sequence length $1024$; architecture and schedules are in \cref{app:hparams}. For each seed, every optimizer starts from the same weights and sees the same batches. Learning rates and short ablations use a \emph{development split}; full-horizon models are scored once on a frozen \emph{held-out test split} of $4{,}096$ contiguous windows. At 417M, learning rates were chosen on 1,500-step development grids and frozen for the 32,000-step runs, with two exceptions: the two-sided SOAP and Dense Coupled KL-Shampoo reference rows use the best development-loss rate of a full-horizon control (\cref{tab:417m,tab:kl_lr_control}).

\input{sections/tab_124m_generated}

\paragraph{Baselines and uncertainty.}
Each track is compared with its own full-rank reference: FP32 two-sided SOAP with per-tensor Householder refreshes every 10 steps for Track~I, and Dense Coupled KL-Shampoo (\cref{sec:dense_kl}) for Track~II. Both references are our own implementations and not the papers' released code. The SOAP reference follows the published algorithm in FP32 (at 417M its better learning rate also uses overlap $V$ transport, \cref{sec:full_basis_impl}); Dense Coupled KL-Shampoo is the coupled update with the scale balancing, RMS cap, BF16 momentum, and batched refresh of \cref{sec:dense_kl}. AdamW~\citep{loshchilov2017decoupled} appears in every full-horizon table as a common reference point that gives the within-track differences a scale; we do not compare against other optimizer families. At 124M we also run one-sided Adam-grafted Shampoo as an uncoupled baseline for Track~II. Full-horizon tables report the seed mean $\pm$ SD ($n=3$ at 124M, $n=2$ at 417M); with two seeds, differences of a few thousandths of a nat should be read cautiously.

\paragraph{Cost metrics.}
\emph{Matrix-optimizer state} excludes embeddings and RMSNorm parameters, which use the same FP32 AdamW in every run. We report it in stored elements per matrix parameter ($\times P_{\mathrm{mat}}$) and in bytes per matrix parameter (B/p); FP32 AdamW is $2.00\times$ and $8.0$\,B/p, and BF16 AdamW would be $4.0$\,B/p. \emph{Optimizer time} is the mean over a refresh cycle on an unloaded GPU, including the orthogonality checks, acceptance tests, and any fallback that fires, and the \emph{estimated step time} adds the preset's median forward and backward time at batch size 128 (\cref{app:mem_formulas,app:per_seed}). \emph{Time to AdamW loss} is the estimated wall-clock time at which a run's development loss first reaches AdamW's final development loss on the same seed, as a fraction of AdamW's full run. It is interpolated between evaluations inside each run's own cosine schedule, so it summarizes these runs and does not predict a shorter schedule.

\subsection{Full-Horizon Pretraining at 124M and 417M}
\label{sec:pretraining}
\input{sections/tab_417m_generated}

\begin{figure}[t]
  \centering
  \includegraphics[width=\textwidth]{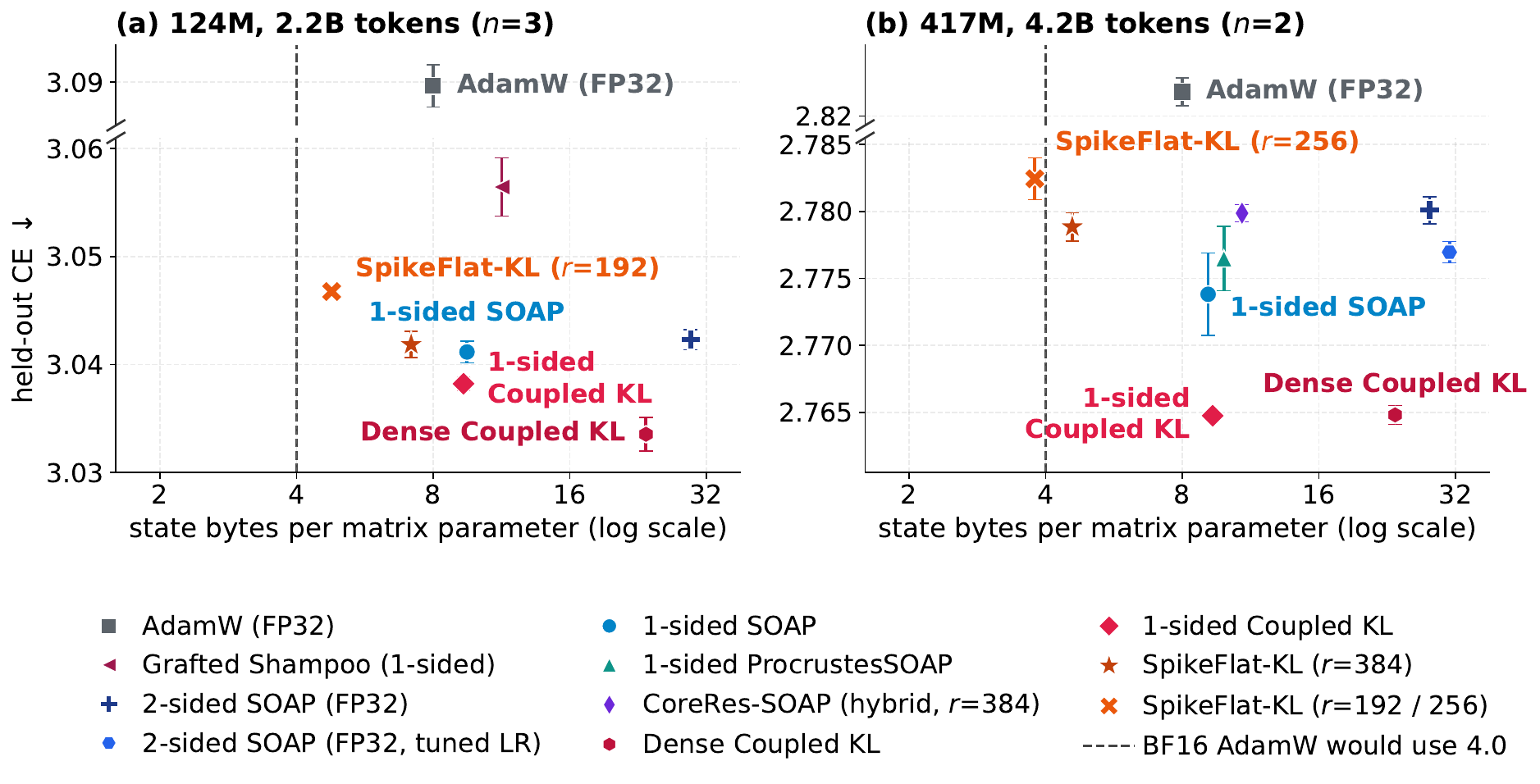}
  \caption{\textbf{Held-out loss against matrix-optimizer state} (bytes per matrix parameter, log axis; dashed line: BF16 AdamW). The vertical axis is broken because AdamW lies $0.03$--$0.06$ nats above every other method. Error bars are $\pm 1$ SD across seeds; nearby 417M points are offset horizontally by up to $5\%$ for legibility. SpikeFlat-KL points use the factored second moment; the dense and one-sided Coupled KL-Shampoo points use none. At 417M the dense point is its reference row (learning rate $0.9\mathrm{e}{-3}$, \cref{tab:417m}).}
  \label{fig:frontier}
\end{figure}

\Cref{tab:124m,tab:417m} give held-out results for both scales, and \cref{fig:frontier} plots loss against optimizer-state bytes.

\paragraph{Track I: SOAP.}
One-sided SOAP matches two-sided SOAP at a fraction of the cost. At 124M the two differ by $0.001$ nats, with $8.9\times$ lower optimizer time for the one-sided version. At 417M one-sided SOAP uses $68\%$ fewer bytes and $6.5\times$ less optimizer time than FP32 two-sided SOAP and finishes $0.0031$ nats below the reference, a difference the size of its own seed SD ($0.0063$ below two-sided SOAP at its grid-chosen rate). Dropping the wide factor therefore buys memory and speed, not quality.

ProcrustesSOAP holds this quality over the full 417M run: it finishes within $0.0027$ nats of one-sided SOAP and $0.0005$ below tuned two-sided SOAP, with $68$ and $47$ rejected panel updates per seed out of roughly $230{,}000$. At this width the panel refresh buys little, since optimizer time falls from $55.5$ to $42.5$\,ms, about $0.5\%$ of the step; its case rests on widths of 4096 and above (\cref{sec:systems}). Hybrid CoreRes-SOAP is $0.0029$ nats behind the reference and costs more than one-sided SOAP.

\paragraph{Track II: coupled KL-Shampoo.}
Coupled KL-Shampoo has the lowest held-out loss at both scales. The dense method is $0.0561$ nats below AdamW at 124M and $0.0570$ at 417M, and $0.0088$ and $0.0122$ nats below two-sided SOAP (at 417M both references are the best learning rate of a full-horizon control: two rates for SOAP, four for the dense method, \cref{tab:kl_lr_control}). The one-sided variant, which drops the $d_{\mathrm{ff}}$-axis factor, is $0.0047$ nats behind the dense method at 124M and level with it at 417M ($0.0006$ ahead on one seed and $0.0004$ behind on the other), with $2.5\times$ fewer state bytes and $2.2\times$ and $3.4\times$ lower optimizer time. We read this as a match within $0.005$ nats. The one-sided variant is behind at 124M. At 417M the dense method's best full-horizon rate is the lowest of the four we tested, where its loss was still falling by $0.001$ nats per step down in rate, so its optimum may lie slightly lower; and the two one-sided 417M seeds agreeing to $10^{-5}$ nats is not a variance estimate. Against the dense method at the rate chosen on short runs ($1.8\mathrm{e}{-3}$) the one-sided variant is $0.0039$ ahead, so the comparison at 417M depends on tuning the dense method at full length. At the same $9.3$--$9.5$\,B/p, one-sided Coupled KL-Shampoo is $0.0029$ (124M) and $0.0091$ (417M) nats below one-sided SOAP.

SpikeFlat-KL approaches the dense method as rank increases. At 417M, rank 384 finishes $0.0140$ nats behind the dense method with about $80\%$ fewer state elements, and rank 256 finishes $0.0176$ behind while storing fewer bytes than BF16 AdamW ($3.8$ against $4.0$\,B/p). On the scale set by AdamW, these are $75\%$ and $69\%$ of the dense method's gain. SpikeFlat-KL was run at one full-horizon learning rate and the dense reference is the best of four, so part of this gap may be tuning (\cref{sec:limitations}). In absolute terms, rank 256 finishes $0.0394$ nats below AdamW with less than half the optimizer state of the FP32 AdamW run ($3.8$ against $8.0$\,B/p) and an estimated $2\%$ longer step, and rank 384 finishes within $0.0019$ nats of tuned two-sided SOAP with $6.5\times$ fewer bytes ($4.6$ against $29.6$\,B/p). One-sided SOAP, at $9.5$\,B/p, remains $0.0050$ nats below rank 384. At 124M, ranks 384 and 192 are $0.0083$ and $0.0132$ nats behind ($85\%$ and $76\%$), and rank 384 is level with two-sided SOAP ($0.0005$ nats ahead) at $7.2$ against $29.6$\,B/p. No SpikeFlat-KL run needed a sketch repair.

\paragraph{Time to reach AdamW's final loss.}
Every other optimizer reaches AdamW's final development loss after $76$--$84\%$ of the steps, which in estimated wall-clock time is $0.79$--$0.88\times$ AdamW's run at 124M and $0.82$--$0.96\times$ at 417M. The cheap methods keep nearly all of the step advantage (at 417M one-sided Coupled KL-Shampoo needs $0.82\times$, and one-sided SOAP and ProcrustesSOAP $0.83\times$). FP32 two-sided SOAP gives most of it back in optimizer time ($0.95\times$), and Dense Coupled KL-Shampoo needs $0.83\times$. This measure moves with the learning rate: for the dense method it is $0.89\times$ at $1.8\mathrm{e}{-3}$ and $0.83\times$ at $0.9\mathrm{e}{-3}$.

\paragraph{Loss during training.}
The lead over AdamW is not constant: at 417M it is $0.04$--$0.08$ nats at step 4,000, shrinks to $0.017$ nats or less by step 16,000 for every method except the dense reference (which runs at about half the learning rate of the others and keeps $0.047$), and is $0.040$--$0.058$ nats at the end (\cref{fig:convergence}, discussed in \cref{app:per_seed}).

\subsection{Diagnostic Ablations at 417M}
\label{sec:causal_ladder}

\begin{figure}[t]
  \centering
  \includegraphics[width=\textwidth]{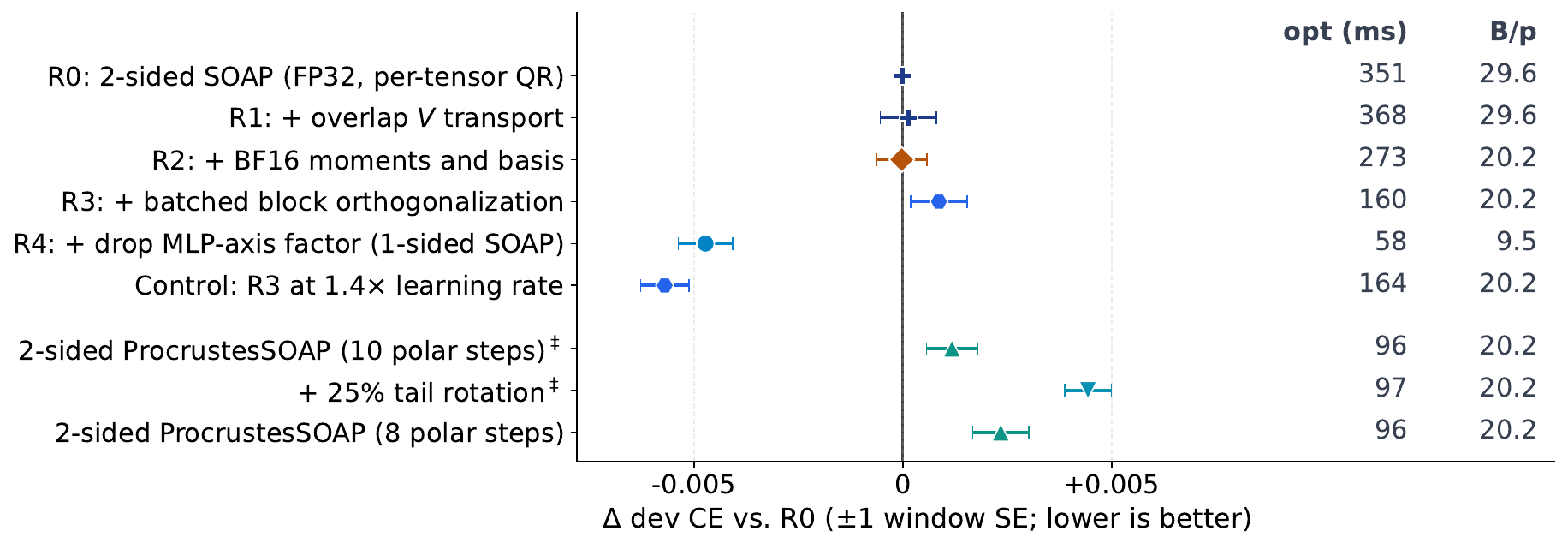}
  \caption{\textbf{From FP32 two-sided SOAP to batched one-sided SOAP, one change at a time (417M, 4,000 steps, seed 206).} Points show the change in development loss relative to R0 with $\pm 1$ SE. The columns give optimizer time and state bytes per matrix parameter. The last three rows are panel-refresh variants of two-sided SOAP ($^\ddagger$ run on 4 GPUs with the same global batch). All rows are in \cref{tab:abl_tracking}.}
  \label{fig:ladder}
\end{figure}

The ablations run 4,000 steps on one seed from identical weights and data and report paired differences on the development split (\cref{fig:ladder}, \cref{tab:abl_lowrank}; remaining rows in \cref{tab:abl_tracking}).

\input{sections/tab_abl_lowrank_generated}

\paragraph{What makes one-sided SOAP cheap.}
Overlap transport, BF16 storage, and batched orthogonalization (R1--R3) together change development loss by less than $0.001$ nats while cutting optimizer time $2.2\times$ and bytes by $32\%$. Dropping the MLP-axis factor (R4) brings optimizer time to $58$\,ms and bytes to $9.5$\,B/p. R4 also lowers loss by $0.0047$ nats, but two-sided R3 at $1.4\times$ the learning rate does the same ($-0.0057$), in line with the full-horizon control. A panel refresh on both axes costs $0.001$--$0.002$ nats relative to R0 and reduces optimizer time from $160$ to $96$\,ms.

\paragraph{Low-rank SOAP on both axes.}
At the shared learning rate, dual-axis CoreRes-SOAP is $0.0847$ nats worse than the hybrid (\cref{tab:abl_lowrank}, Part~C). Its best result across five learning rates is $0.0430$ nats worse than the hybrid and $0.0486$ worse than SpikeFlat-KL at the same rank, which also stores less. The rates on either side of the best one are worse, but the sweep is not monotone and has one seed, so we treat $0.043$ as approximate.

\paragraph{Coupled KL-Shampoo controls.}
Coupled KL-Shampoo is $0.0397$ nats better than uncoupled grafted Shampoo, with no QR repairs against $180$ (Part~D). Adding the factored second moment to the dense method costs $0.0029$ nats; relative to that row, low-rank sketching costs a further $0.0055$ nats at rank 384 and $0.0097$ at rank 256. One-sided Coupled KL-Shampoo is $0.0020$ nats behind the dense method at the shared learning rate and $0.0079$ ahead of one-sided SOAP at similar state. Across three rates it improves monotonically, from $+0.0047$ at $1.6\mathrm{e}{-3}$ to $-0.0015$ at $2.5\mathrm{e}{-3}$, the highest we tried; the dense method was run at one rate. Its full-horizon rows (\cref{tab:124m,tab:417m}) use the dense method's learning rates.

\paragraph{Second moment and whitener.}
At rank 256 the factored second moment matches the dense one within $0.0006$ nats while saving one full $mn$ buffer, and is $0.0057$ nats better than no second moment (Part~E). Removing the whiteners ($P_L = P_R = I$) leaves a factored-$V$ Adam that is $0.083$ nats worse than SpikeFlat-KL with the same second moment, at the best of four learning rates, with the rates on either side worse. That gap is an order of magnitude larger than any difference among the SpikeFlat-KL variants: the gain comes from the coupled whitener, not from the second-moment wrapper. A Nystr\"om sketch transport and a Rayleigh--Ritz rotation of the refreshed basis did not lower loss either (\cref{tab:transport_app}).

\paragraph{A wider model.}
In a preliminary 1,500-step run on a 915M model with $d_{\mathrm{model}} = 4096$ (\cref{tab:wide_app}), ProcrustesSOAP lowers one-sided SOAP's optimizer time $1.39\times$, from $215.5$ to $155.3$\,ms, at $+0.0031$ development loss and with no rejected panel updates.

\subsection{State and Refresh Cost at Larger Widths}
\label{sec:systems}
\Cref{tab:systems_mem} gives exact state counts for 1.2B, 7B, and 70B presets and optimizer times extrapolated from one or two measured blocks on a single GPU with synthetic gradients. These are cost estimates only; we have no loss measurements above 915M.

\paragraph{State.}
At 70B widths FP32 two-sided SOAP would need $9.18\times$ elements ($2{,}341$\,GiB), one-sided SOAP and ProcrustesSOAP $3.42\times$ ($526$\,GiB), and one-sided Coupled KL-Shampoo $3.12\times$ ($489$\,GiB). SpikeFlat-KL at rank 512 stores no $d^2$ factor and no dense second moment; its state falls from $1.87\times$ at 1.2B to $1.20\times$ at 70B, or $167$\,GiB against $255$\,GiB for BF16 AdamW ($35\%$ fewer bytes).

\input{sections/tab_systems_generated}

\begin{figure}[t]
  \centering
  \includegraphics[width=\textwidth]{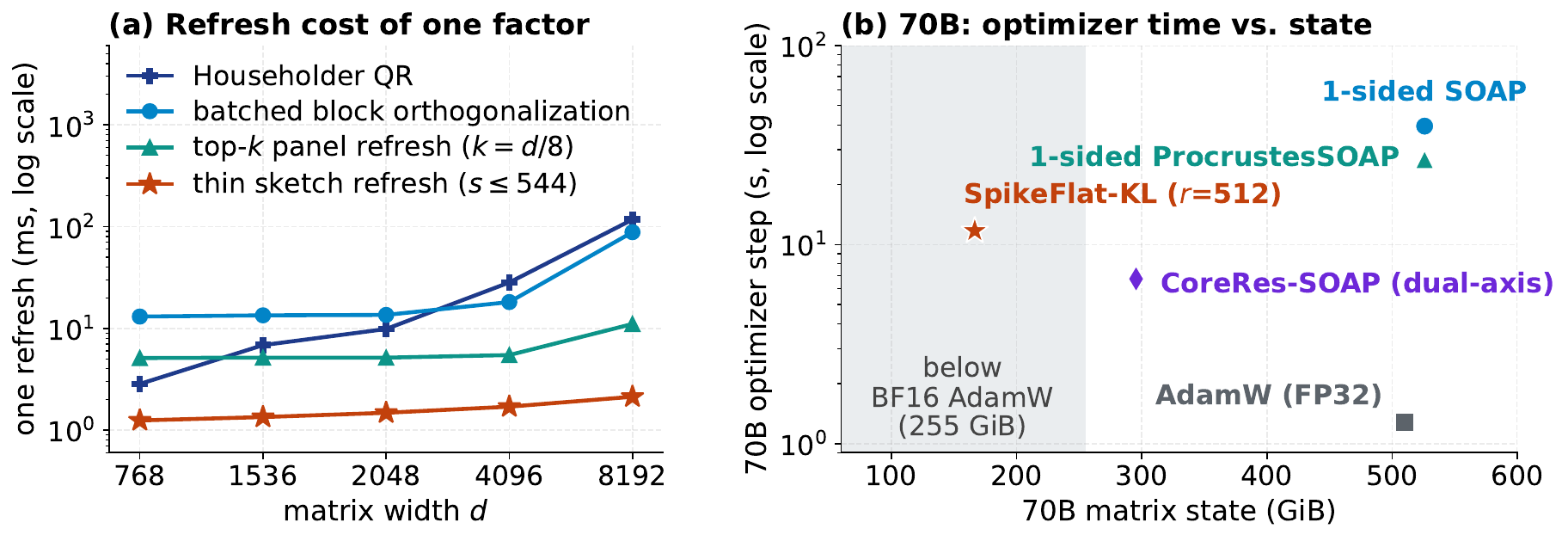}
  \caption{\textbf{Refresh cost and projected 70B cost.} (a)~Median time of one refresh of a synthetic factor of width $d$: the panel refresh is faster than both full-basis methods from $d = 1536$, and the thin sketch refresh is fastest at every width. (b)~Extrapolated mean optimizer time at 70B against matrix-optimizer state (one measured block $\times$ 80 layers, one GPU, synthetic gradients, no sharding); the shaded region is below BF16 AdamW's 255\,GiB.}
  \label{fig:systems}
\end{figure}

\paragraph{Time.}
Full-width refreshes dominate one-sided SOAP at these sizes. A ProcrustesSOAP panel refresh is $3.8\times$ shorter than a full refresh at 7B and $5.4\times$ shorter at 70B; with its full reset every 50 steps included, mean optimizer time at 70B falls from $39.4$ to $26.8$\,s. One-sided Coupled KL-Shampoo, with a full-width refresh every 5 steps, averages $39.8$\,s, about the same as one-sided SOAP. SpikeFlat-KL averages $11.7$\,s at 70B and AdamW $1.27$\,s. For a single matrix of width 8192 (\cref{fig:systems}a), a panel refresh takes $11.0$\,ms against $117.2$\,ms for Householder QR and $88.2$\,ms for batched block orthogonalization, and a thin sketch refresh takes $2.1$\,ms.

%% file: sections/tab_124m_generated.tex

\begin{table}[b]
\centering
\footnotesize
\setlength{\tabcolsep}{3.0pt}
\renewcommand{\arraystretch}{1.18}
\caption{\textbf{124M FineWeb-Edu, full horizon (2.20B tokens, 16{,}800 steps, 1 GPU, $n=3$ seeds).} Held-out test CE as seed mean $\pm$ SD (evaluation SE $\approx$0.012). $\Delta$: matched-seed difference to the full-rank reference of the same track (ref.); brackets give the evaluation SE of that paired difference, which excludes seed-to-seed variation ($\pm$ SD in the CE column). AdamW is listed only as a common reference point. State (elements, bytes), optimizer time (Opt), estimated step time (with the optimizer\textquotesingle s share), and time to AdamW loss are defined in \cref{sec:setup}; ordinary and refresh-step timings are in \Cref{tab:timing_app}.}
\label{tab:124m}
\begin{tabularx}{\linewidth}{@{}>{\raggedright\arraybackslash}Xccccccc@{}}
\toprule
Optimizer & \shortstack{Held-out\\CE $\downarrow$} & \shortstack{$\Delta$ vs.\\track ref.} & \shortstack{Elements\\($\times P_{\mathrm{mat}}$)} & \shortstack{Bytes\\(B/p)} & \shortstack{Opt\\(ms)} & \shortstack{Est.\ step\\(ms, \% opt)} & \shortstack{Time to\\AdamW loss} \\
\midrule
\multicolumn{8}{@{}l}{\textit{Common reference point}} \\
AdamW (FP32) & 3.0897\,{\scriptsize$\pm$0.0020} & --- & 2.00$\times$ & 8.0 & 3.0 & 1195\,{\scriptsize(0.2\%)} & --- \\
\midrule
\multicolumn{8}{@{}l}{\textit{Track I: SOAP (moments in the rotated basis)}} \\
2-sided SOAP (FP32) & 3.0423\,{\scriptsize$\pm$0.0009} & ref. & 7.39$\times$ & 29.6 & 139.2 & 1331\,{\scriptsize(10.5\%)} & 0.88$\times$ \\
1-sided SOAP & 3.0412\,{\scriptsize$\pm$0.0010} & $-0.0011$\,{\scriptsize[0.0002]} & 3.83$\times$ & 9.5 & 15.6 & 1207\,{\scriptsize(1.3\%)} & 0.81$\times$ \\
\midrule
\multicolumn{8}{@{}l}{\textit{Track II: coupled KL-Shampoo, with grafted Shampoo as a baseline (moments in parameter coordinates)}} \\
Dense Coupled KL-Shampoo & \textbf{3.0335}\,{\scriptsize$\pm$0.0016} & ref. & 9.08$\times$ & 23.6 & 45.6 & 1237\,{\scriptsize(3.7\%)} & 0.79$\times$ \\
1-sided Coupled KL-Shampoo & 3.0382\,{\scriptsize$\pm$0.0006} & $+0.0047$\,{\scriptsize[0.0002]} & 3.75$\times$ & 9.3 & 20.7 & 1212\,{\scriptsize(1.7\%)} & 0.79$\times$ \\
Grafted Shampoo (1-sided) & 3.0564\,{\scriptsize$\pm$0.0027} & $+0.0229$\,{\scriptsize[0.0003]} & 4.75$\times$ & 11.3 & 25.9 & 1217\,{\scriptsize(2.1\%)} & 0.85$\times$ \\
SpikeFlat-KL (Fact.-$V, r=384$) & 3.0418\,{\scriptsize$\pm$0.0012} & $+0.0083$\,{\scriptsize[0.0002]} & 2.72$\times$ & 7.2 & 30.9 & 1222\,{\scriptsize(2.5\%)} & 0.82$\times$ \\
SpikeFlat-KL (Fact.-$V, r=192$) & 3.0468\,{\scriptsize$\pm$0.0005} & $+0.0132$\,{\scriptsize[0.0003]} & 1.93$\times$ & 4.8 & 20.0 & 1212\,{\scriptsize(1.7\%)} & 0.82$\times$ \\
\bottomrule
\end{tabularx}
\end{table}

%% file: sections/tab_417m_generated.tex

\begin{table}[t]
\centering
\footnotesize
\setlength{\tabcolsep}{3.0pt}
\renewcommand{\arraystretch}{1.18}
\caption{\textbf{417M FineWeb-Edu, full horizon (4.19B tokens, 32{,}000 steps, $n=2$ seeds).} Columns as in \Cref{tab:124m} (evaluation SE $\approx$0.013; per-seed values in \Cref{tab:per_seed_417m}). The Track~I reference is two-sided SOAP at the better of its two learning rates ($2.5\mathrm{e}{-3}$), which also uses overlap $V$ transport; the $1.8\mathrm{e}{-3}$ row is the rate chosen on the 1,500-step grid. The Track~II reference is Dense Coupled KL-Shampoo at the best of its four full-horizon learning rates ($0.9\mathrm{e}{-3}$, the lowest tested; \Cref{tab:kl_lr_control}); its $1.8\mathrm{e}{-3}$ row and the 1-sided row use the short-run choice, which for the 1-sided method is also its best full-horizon rate.}
\label{tab:417m}
\begin{tabularx}{\linewidth}{@{}>{\raggedright\arraybackslash}Xccccccc@{}}
\toprule
Optimizer & \shortstack{Held-out\\CE $\downarrow$} & \shortstack{$\Delta$ vs.\\track ref.} & \shortstack{Elements\\($\times P_{\mathrm{mat}}$)} & \shortstack{Bytes\\(B/p)} & \shortstack{Opt\\(ms)} & \shortstack{Est.\ step\\(ms, \% opt)} & \shortstack{Time to\\AdamW loss} \\
\midrule
\multicolumn{8}{@{}l}{\textit{Common reference point}} \\
AdamW (FP32) & 2.8218\,{\scriptsize$\pm$0.0011} & --- & 2.00$\times$ & 8.0 & 8.0 & 2526\,{\scriptsize(0.3\%)} & --- \\
\midrule
\multicolumn{8}{@{}l}{\textit{Track I: SOAP (moments in the rotated basis)}} \\
2-sided SOAP (FP32, $2.5\mathrm{e}{-3}$) & 2.7770\,{\scriptsize$\pm$0.0008} & ref. & 7.39$\times$ & 29.6 & 361.0 & 2879\,{\scriptsize(12.5\%)} & 0.96$\times$ \\
2-sided SOAP (FP32, $1.8\mathrm{e}{-3}$) & 2.7801\,{\scriptsize$\pm$0.0010} & $+0.0031$\,{\scriptsize[0.0003]} & 7.39$\times$ & 29.6 & 361.0 & 2879\,{\scriptsize(12.5\%)} & 0.95$\times$ \\
1-sided SOAP & 2.7738\,{\scriptsize$\pm$0.0031} & $-0.0031$\,{\scriptsize[0.0004]} & 3.83$\times$ & 9.5 & 55.5 & 2574\,{\scriptsize(2.2\%)} & 0.83$\times$ \\
1-sided ProcrustesSOAP & 2.7765\,{\scriptsize$\pm$0.0024} & $-0.0005$\,{\scriptsize[0.0003]} & 3.83$\times$ & 9.5 & 42.5 & 2561\,{\scriptsize(1.7\%)} & 0.83$\times$ \\
CoreRes-SOAP (hybrid, $r=384$) & 2.7799\,{\scriptsize$\pm$0.0006} & $+0.0029$\,{\scriptsize[0.0003]} & 4.32$\times$ & 10.8 & 72.6 & 2591\,{\scriptsize(2.8\%)} & 0.86$\times$ \\
\midrule
\multicolumn{8}{@{}l}{\textit{Track II: coupled KL-Shampoo (moments in parameter coordinates)}} \\
Dense Coupled KL-Shampoo ($0.9\mathrm{e}{-3}$) & 2.7648\,{\scriptsize$\pm$0.0007} & ref. & 9.08$\times$ & 23.6 & 266.6 & 2785\,{\scriptsize(9.6\%)} & 0.83$\times$ \\
Dense Coupled KL-Shampoo ($1.8\mathrm{e}{-3}$) & 2.7686\,{\scriptsize$\pm$0.0027} & $+0.0038$\,{\scriptsize[0.0004]} & 9.08$\times$ & 23.6 & 266.6 & 2785\,{\scriptsize(9.6\%)} & 0.89$\times$ \\
1-sided Coupled KL-Shampoo & \textbf{2.7647}\,{\scriptsize$\pm$0.0000} & $-0.0001$\,{\scriptsize[0.0004]} & 3.75$\times$ & 9.3 & 77.5 & 2596\,{\scriptsize(3.0\%)} & 0.82$\times$ \\
SpikeFlat-KL (Fact.-$V, r=384$) & 2.7788\,{\scriptsize$\pm$0.0011} & $+0.0140$\,{\scriptsize[0.0004]} & 1.86$\times$ & 4.6 & 80.9 & 2599\,{\scriptsize(3.1\%)} & 0.85$\times$ \\
SpikeFlat-KL (Fact.-$V, r=256$) & 2.7824\,{\scriptsize$\pm$0.0016} & $+0.0176$\,{\scriptsize[0.0005]} & 1.59$\times$ & 3.8 & 60.6 & 2579\,{\scriptsize(2.4\%)} & 0.86$\times$ \\
\bottomrule
\end{tabularx}
\end{table}

%% file: sections/tab_abl_lowrank_generated.tex

\begin{table}[t]
\centering
\footnotesize
\setlength{\tabcolsep}{3.2pt}
\renewcommand{\arraystretch}{1.12}
\caption{\textbf{Low-rank compression and coupled-whitening controls (Parts C--E).} 417M, 4{,}000 steps, seed 206, development split; matrix learning rate $2.0\mathrm{e}{-3}$ unless stated. $\Delta$: paired per-window difference to the block reference (block-bootstrap SE). Repairs: rejected panel updates / Householder QR fallbacks / sketch fallbacks. Parts A--B are in \Cref{tab:abl_tracking}.}
\label{tab:abl_lowrank}
\begin{tabularx}{\linewidth}{@{}>{\raggedright\arraybackslash}Xcccccc@{}}
\toprule
Configuration & \shortstack{Dev\\CE $\downarrow$} & \shortstack{$\Delta$ vs.\ block\\reference (SE)} & \shortstack{Elements\\($\times P_{\mathrm{mat}}$)} & \shortstack{Bytes\\(B/p)} & \shortstack{Opt\\(ms)} & Repairs \\
\midrule
\multicolumn{7}{@{}l}{\textit{Part C: CoreRes-SOAP ($r=384$), one compressed axis vs.\ both (reference: hybrid)}} \\
CoreRes-SOAP (hybrid, $r=384$) & 3.1796 & ref. & 4.32$\times$ & 10.8 & 76.1 & 0/6/0 \\
CoreRes-SOAP (dual-axis, LR $8\mathrm{e}{-4}$) & 3.2541 & $+0.0745$ (0.0009) & 2.93$\times$ & 6.7 & 39.1 & 0/0/0 \\
CoreRes-SOAP (dual-axis, LR $1.2\mathrm{e}{-3}$) & 3.2370 & $+0.0574$ (0.0010) & 2.93$\times$ & 6.7 & 39.3 & 0/0/0 \\
CoreRes-SOAP (dual-axis, LR $2.0\mathrm{e}{-3}$) & 3.2643 & $+0.0847$ (0.0010) & 2.93$\times$ & 6.7 & 42.6 & 0/0/0 \\
CoreRes-SOAP (dual-axis, LR $2.8\mathrm{e}{-3}$) & 3.2226 & $+0.0430$ (0.0009) & 2.93$\times$ & 6.7 & 39.0 & 0/0/0 \\
CoreRes-SOAP (dual-axis, LR $4.2\mathrm{e}{-3}$) & 3.2279 & $+0.0483$ (0.0010) & 2.93$\times$ & 6.7 & 39.8 & 0/0/0 \\
\midrule
\multicolumn{7}{@{}l}{\textit{Part D: coupled KL-Shampoo controls (reference: Dense Coupled KL-Shampoo)}} \\
Dense Coupled KL-Shampoo (2-sided) & 3.1656 & ref. & 9.08$\times$ & 23.6 & 353.2 & 0/0/0 \\
Dense Coupled KL-Shampoo + Fact.-$V$ & 3.1685 & $+0.0029$ (0.0007) & 9.08$\times$ & 23.6 & 272.1 & 0/0/0 \\
1-sided Coupled KL-Shampoo (LR $1.6\mathrm{e}{-3}$) & 3.1703 & $+0.0047$ (0.0007) & 3.75$\times$ & 9.3 & 73.6 & 0/0/0 \\
1-sided Coupled KL-Shampoo (LR $2.0\mathrm{e}{-3}$) & 3.1677 & $+0.0020$ (0.0006) & 3.75$\times$ & 9.3 & 73.8 & 0/2/0 \\
1-sided Coupled KL-Shampoo (LR $2.5\mathrm{e}{-3}$) & 3.1641 & $-0.0015$ (0.0008) & 3.75$\times$ & 9.3 & 73.1 & 0/1/0 \\
Grafted Shampoo (2-sided, uncoupled) & 3.2053 & $+0.0397$ (0.0008) & 10.08$\times$ & 25.6 & 354.6 & 0/180/0 \\
SpikeFlat-KL (Fact.-$V, r=384$) & 3.1740 & $+0.0083$ (0.0007) & 1.86$\times$ & 4.6 & 86.8 & 0/0/0 \\
\midrule
\multicolumn{7}{@{}l}{\textit{Part E: SpikeFlat-KL ($r=256$) second-moment mode and the $P_L{=}P_R{=}I$ control (reference: Dense-$V$)}} \\
SpikeFlat-KL (Dense-$V, r=256$) & 3.1775 & ref. & 2.59$\times$ & 5.8 & 59.2 & 0/0/0 \\
SpikeFlat-KL (Fact.-$V, r=256$) & 3.1782 & $+0.0006$ (0.0007) & 1.59$\times$ & 3.8 & 65.6 & 0/0/0 \\
SpikeFlat-KL (Zero-$V, r=256$) & 3.1839 & $+0.0064$ (0.0008) & 1.59$\times$ & 3.8 & 58.7 & 0/0/0 \\
Factored-$V$ only ($P_L{=}P_R{=}I$, LR $4.5\mathrm{e}{-4}$) & 3.2865 & $+0.1090$ (0.0012) & 1.00$\times$ & 2.0 & 15.0 & 0/0/0 \\
Factored-$V$ only ($P_L{=}P_R{=}I$, LR $8\mathrm{e}{-4}$) & 3.2615 & $+0.0840$ (0.0010) & 1.00$\times$ & 2.0 & 15.1 & 0/0/0 \\
Factored-$V$ only ($P_L{=}P_R{=}I$, LR $1.4\mathrm{e}{-3}$) & 3.2693 & $+0.0918$ (0.0011) & 1.00$\times$ & 2.0 & 15.0 & 0/0/0 \\
Factored-$V$ only ($P_L{=}P_R{=}I$, LR $2.0\mathrm{e}{-3}$) & 3.3017 & $+0.1242$ (0.0012) & 1.00$\times$ & 2.0 & 15.1 & 0/0/0 \\
\bottomrule
\end{tabularx}
\end{table}

%% file: sections/tab_systems_generated.tex

\begin{table}[t]
\centering
\footnotesize
\setlength{\tabcolsep}{3.2pt}
\renewcommand{\arraystretch}{1.16}
\caption{\textbf{Analytical state and extrapolated 1-GPU optimizer time at 1.2B, 7B and 70B parameters.} Low-rank methods use rank 512. State elements per matrix parameter are exact (\cref{app:mem_formulas}); GiB is total matrix-optimizer state at 70B. Times (s) are ordinary step / refresh step / cycle mean, extrapolated from 2 measured blocks (7B) or 1 block (70B) on one GPU, synthetic gradients, no sharding; ---: not benchmarked. For ProcrustesSOAP the refresh entry is a panel refresh; its full reset every 50 steps is counted in the mean. The 1-sided Coupled KL-Shampoo row is from a rerun of the benchmark (\cref{tab:timing_app}).}
\label{tab:systems_mem}
\begin{tabularx}{\linewidth}{@{}>{\raggedright\arraybackslash}Xcccc@{}}
\toprule
Method & \shortstack{Elements ($\times P_{\mathrm{mat}}$)\\1.2B / 7B / 70B} & \shortstack{70B state\\(GiB)} & \shortstack{7B optimizer time (s)\\ordinary / refresh / mean} & \shortstack{70B optimizer time (s)\\ordinary / refresh / mean} \\
\midrule
AdamW (FP32) & 2.00 / 2.00 / 2.00 & 510 & 0.11 / --- / 0.11 & 1.28 / --- / 1.27 \\
AdamW (BF16 reference) & 2.00 / 2.00 / 2.00 & 255 & --- & --- \\
2-sided SOAP (FP32) & 7.83 / 7.83 / 9.18 & 2341 & --- & --- \\
2-sided SOAP (BF16) & 7.83 / 7.83 / 9.18 & 1628 & --- & --- \\
1-sided SOAP & 3.73 / 3.73 / 3.42 & 526 & 0.99 / 8.41 / 1.73 & 21.9 / 197 / 39.4 \\
1-sided ProcrustesSOAP & 3.73 / 3.73 / 3.42 & 526 & 1.00 / 2.24 / 1.25 & 22.0 / 36.4 / 26.8 \\
1-sided Coupled KL-Shampoo & 3.59 / 3.59 / 3.12 & 489 & 0.77 / 8.12 / 2.24 & 17.1 / 131 / 39.8 \\
CoreRes-SOAP (hybrid) & 4.28 / 4.00 / 3.56 & 551 & --- & --- \\
CoreRes-SOAP (dual-axis) & 2.96 / 2.48 / 2.21 & 295 & 0.48 / 2.26 / 0.66 & 5.63 / 16.9 / 6.73 \\
SpikeFlat-KL (Fact.-$V$) & 1.87 / 1.44 / 1.20 & 167 & 0.80 / 1.73 / 1.27 & 9.43 / 14.1 / 11.7 \\
\bottomrule
\end{tabularx}
\end{table}

%% file: sections/06_discussion_and_limitations.tex
\section{Discussion and Limitations}
\label{sec:limitations}

\paragraph{Which method to use.}
\begin{enumerate}[leftmargin=1.5em,itemsep=2pt,topsep=3pt]
  \item \textbf{Lowest loss at moderate width ($d_{\mathrm{model}} \le 2048$):} Coupled KL-Shampoo. The one-sided variant is within $0.005$ nats of the dense method at 124M and 417M with $2.5\times$ fewer state bytes and $2.2$--$3.4\times$ lower optimizer time, so it is where we would start.
  \item \textbf{Within SOAP:} one-sided SOAP, which matches learning-rate-tuned two-sided SOAP at $6.5\times$ lower optimizer time. Against one-sided Coupled KL-Shampoo at the same bytes it finishes $0.003$--$0.009$ nats higher and saves under $1\%$ of the step.
  \item \textbf{$d_{\mathrm{model}} \ge 4096$:} ProcrustesSOAP. \emph{Preliminary:} its quality is established at 417M, where the speedup is negligible; the speedups at larger widths come from a 1,500-step run and extrapolated timings.
  \item \textbf{Tight memory:} SpikeFlat-KL, which stores no $d^2$ buffer and fewer bytes than BF16 AdamW at rank 256 (417M) and rank 512 (7B--70B presets). At 417M, rank 256 finishes $0.039$ nats below AdamW and rank 384 within $0.002$ nats of tuned two-sided SOAP.
\end{enumerate}

\paragraph{Limitations.}
\emph{What the low-rank comparison shows.} Dual-axis CoreRes-SOAP and SpikeFlat-KL differ in more than the form of the low-rank operator: the moment frame, coupled versus uncoupled factors, the treatment of the discarded spectrum, and the second-moment parameterization all change together. The experiments show that one construction degrades and the other does not, without isolating which difference is responsible. We also ran no control that recomputes each eigenbasis from scratch at every refresh, so the value of warm-starting itself is taken from prior practice, and we did not sweep the refresh interval.

\emph{Learning rates, seeds, and baselines.} The dual-axis CoreRes-SOAP and factored-$V$ identity sweeps have their best rate inside the grid, but each has four or five points and one seed, so the gaps of $0.043$ and $0.083$ nats are approximate. The one-sided Coupled KL-Shampoo sweep ends at its highest rate. The second-order methods use $\beta_1 = \beta_2 = \beta_{\mathrm{shampoo}} = 0.95$ on matrix parameters (\cref{app:hparams}), and we report no sweep over them. At 124M the two Coupled KL-Shampoo variants share one full-horizon learning rate, chosen for the dense method. At 417M a full-horizon control (\cref{tab:kl_lr_control}) brackets the one-sided method's rate among three. The dense method, run at four rates, is best at the lowest, by $0.004$ nats over the short-run choice; the gain per step down in rate has shrunk to $0.001$, but its optimum may still lie lower, which would widen every Track~II gap at 417M. SpikeFlat-KL has a single full-horizon rate per rank, so its gap to the dense reference, which is the best of four, is not a comparison of equally tuned methods: over its four rates the dense method's own held-out loss moves by $0.007$ nats. At 417M the one-sided runs used 2 GPUs and the dense runs 1. Full-horizon runs use three seeds at 124M and two at 417M; the 417M ablations and the 915M run use one. Every comparison uses one batch size per scale ($131$k tokens per update at 124M and 417M, \cref{tab:hparams}); we did not test whether the rankings or the gaps to AdamW change with smaller batches and more updates at the same token budget. All models tie the input embedding to the output head. That matrix is trained by the shared AdamW group in every run and is never preconditioned by a matrix optimizer, so the tying is common to all rows, but we did not test whether the comparisons hold with an untied head. Comparisons are within each family, against our own implementations of two-sided SOAP and Dense Coupled KL-Shampoo: we compare against no other optimizer family and no external low-rank Shampoo implementation such as Sketchy or COSMOS, and AdamW, the only first-order reference, has a single full-horizon learning rate per scale and no row in the 4,000-step ablations. At 124M the two-sided SOAP reference was run at a single learning rate, while one-sided SOAP's rate was picked from a sweep.

\emph{Analysis.} \Cref{prop:sandwich} covers only the linear update before the RMS cap, \cref{lem:transport} bounds one refresh and not the accumulated error, and the singular-value statistics behind the polar iteration (\cref{sec:procrustes}) come from one 1,000-step probe at 124M.

\emph{Cost.} Because of its periodic resets, ProcrustesSOAP remains $O(d^3)$ asymptotically, and SpikeFlat-KL still stores an $O(mn)$ momentum. Training used a single node with at most 8 GPUs, and the 7B and 70B timings do not model sharded or distributed execution~\citep{shi2023distributed,ahn2025dion}.

%% file: sections/07_conclusion.tex
\section{Conclusion}
\label{sec:conclusion}

We asked how much of a Kronecker eigenbasis needs updating at each refresh, and what must happen to the optimizer's moments when it moves. Inside SOAP, a full basis on the narrow axis is enough, and refreshing only its leading eighth between resets stays within $0.003$ nats at 417M, provided the moments are transported with the basis; a low-rank basis works on one axis but not on both. In coupled KL-Shampoo nothing needs transporting. A full basis on the narrow axis alone stays within $0.005$ nats of the dense method at both scales, and a low-rank basis on both axes is enough, because an identity-plus-low-rank whitener still acts on every direction: SpikeFlat-KL finishes within $0.014$--$0.018$ nats of the dense method at 417M ($69$--$75\%$ of its gain over AdamW) and can store fewer bytes than BF16 AdamW; at rank 256 it finishes $0.039$ nats below AdamW with less than half the optimizer state of the FP32 AdamW baseline. Open items are full-horizon learning-rate tuning of SpikeFlat-KL and of the dense method below its lowest tested rate, a panel refresh for coupled KL-Shampoo, multi-seed results above one billion parameters, and sharded execution of the thin sketches.

%% file: sections/08_appendix.tex
\section{Proofs of Analytical Results}
\label{app:proofs}

\begin{proof}[Proof of \cref{lem:transport}]
Write $Y = C Q + E$. Because $Q, U \in \Stiefel(d, s)$, we have $\opnorm{Q^\top U} \le 1$, and $P_\perp = I_d - Q Q^\top$ is an orthogonal projector ($P_\perp^2 = P_\perp$). Therefore,
\begin{align*}
  \opnorm{Y Q^\top U - C U}
  &= \opnorm{E Q^\top U - C (I_d - Q Q^\top) U} \\
  &\le \opnorm{E} \opnorm{Q^\top U} + \opnorm{C P_\perp \cdot P_\perp U}
  \le \opnorm{E} + \opnorm{C (I_d - Q Q^\top)} \sin \theta_{\max},
\end{align*}
since the singular values of $(I_d - Q Q^\top) U$ are $\{\sin \theta_i(Q, U)\}_{i=1}^s$, so $\opnorm{(I_d - Q Q^\top) U} = \sin \theta_{\max}$. Symmetry of $C$ is not required.
\end{proof}

\begin{proof}[Proof of \cref{prop:ppca}]
Following Tipping and Bishop~\citep{tipping1999ppca} for a fixed basis, complete $Q \in \Stiefel(d, r)$ to $[Q, Q_\perp] \in O(d)$. Then $\hat{C}(\bar\lambda) = Q \Lambda_r Q^\top + \bar\lambda\, Q_\perp Q_\perp^\top$ has $\det \hat{C}(\bar\lambda) = \bar\lambda^{d-r} \det(\Lambda_r)$ and $\hat{C}(\bar\lambda)^{-1} = Q \Lambda_r^{-1} Q^\top + \bar\lambda^{-1} Q_\perp Q_\perp^\top$. Twice the forward KL divergence is
\[
  2 \KL\big(\Ncal(0, C) \,\|\, \Ncal(0, \hat{C}(\bar\lambda))\big)
  = \sum_{i=1}^r \!\left(\log \Lambda_{r,ii} + \frac{q_i^\top C q_i}{\Lambda_{r,ii}}\right)
  + (d - r) \log \bar\lambda + \frac{\tr(Q_\perp Q_\perp^\top C)}{\bar\lambda} - \log\det(C) - d.
\]
Zeroing the derivative in $\Lambda_{r,ii} > 0$ gives $\Lambda_{r,ii}^\star = q_i^\top C q_i$. With $\Theta_\perp = \tr((I_d - Q Q^\top) C) > 0$, the derivative in $\bar\lambda > 0$ is $((d - r)\bar\lambda - \Theta_\perp)/\bar\lambda^2$, which changes sign from negative to positive uniquely at $\bar\lambda_\perp^\star = \Theta_\perp / (d - r)$.
\end{proof}

\paragraph{The factored second moment and the whitener.}
Write the pre-cap SpikeFlat-KL update of \cref{sec:spikeflat} as a linear map of $\hat M_t$.

\begin{proposition}[SPD congruence and log-majorization of the $V^{-1/4}$ sandwich]
\label{prop:sandwich}
Let $A = P_R \otimes P_L \succ 0$ (in exact arithmetic) and $B = \diag(\operatorname{vec}((\sqrt{\hat V_t} + \epsilon)^{-1})) \succ 0$ (dense or factored $\hat V_t$). Then:
(a)~the pre-cap operator $S = B^{1/2} A B^{1/2}$ is symmetric positive definite, so $\langle \hat M_t, S(\hat M_t)\rangle_F > 0$ for every nonzero $\hat M_t$ (this characterizes the pre-cap linear map and does not by itself imply descent on $G_t$ or after RMS capping); and
(b)~for $S_\star = (B A^2 B)^{1/2} = H_{\mathrm{eff}}^{-1/2}$ with implied curvature $H_{\mathrm{eff}} = B^{-1} A^{-2} B^{-1}$, Araki's log-majorization inequality~\citep{araki1990lieb} yields $S \preclog S_\star$, so $\det(S) = \det(S_\star)$ and $\kappa(S) \le \kappa(S_\star)$, with equality when $A$ and $B$ commute.
\end{proposition}

\begin{proof}[Proof of \cref{prop:sandwich}]
(a)~Since $P_L, P_R \succ 0$ (in exact arithmetic), $A = P_R \otimes P_L \succ 0$. For any nonzero $M \in \R^{m \times n}$ with $v = \operatorname{vec}(M) \neq 0$, $B \succ 0$ implies $y = B^{1/2} v \neq 0$, so $\langle M, S(M) \rangle_F = v^\top B^{1/2} A B^{1/2} v = y^\top A y > 0$. Thus $S$ is symmetric and strictly positive definite.

(b)~For $A, B \succ 0$, Araki's log-majorization inequality~\citep{araki1990lieb} at exponent $2$ gives $(B^{1/2} A B^{1/2})^2 \preclog B A^2 B$. Taking positive square roots of ordered eigenvalue products preserves log-majorization, yielding $S \preclog (B A^2 B)^{1/2} = S_\star$, i.e.\ $\prod_{i=1}^j \lambda_i^{\downarrow}(S) \le \prod_{i=1}^j \lambda_i^{\downarrow}(S_\star)$ for $1 \le j \le mn$ with equality at $j = mn$ ($\det S = \det S_\star$). Taking $j = 1$ gives $\lambda_{\max}(S) \le \lambda_{\max}(S_\star)$, and combining $j = mn - 1$ with $\det S = \det S_\star$ gives $\lambda_{\min}(S) \ge \lambda_{\min}(S_\star)$; hence $\kappa(S) \le \kappa(S_\star)$. When $A$ and $B$ commute, $S = AB = S_\star$ so equality holds; commutativity is sufficient rather than necessary, since non-commuting $A, B$ can still share extreme eigenvalues.
\end{proof}

\section{Batched Orthogonalization and Mixed Precision}
\label{app:batched}

\paragraph{Batched orthogonalization.}
We stack same-shape layers across depth and orthogonalize the stack in one compiled call, using two-pass block Gram--Schmidt (BCGS2)~\citep{jalby1991stability} over 8 column panels with shifted Cholesky-QR~\citep{fukaya2020shifted} inside each panel. After each refresh we check $\|Q^\top Q - I\|_\infty < 10^{-2}$ for every matrix and redo only the failures with Householder QR, which happened 4 and 6 times in the two 32,000-step one-sided SOAP runs (\cref{tab:per_seed_417m}).

\paragraph{Precision.}
We store $C_L, C_R$ in FP32 and $Q_L, Q_R, M', V'$ in BF16. Two operations of the full refresh need strict IEEE FP32 with TF32 disabled: the Gram matrix inside Cholesky-QR and the full-width product $C_t Q_{\mathrm{old}}$. With TF32 enabled there, repairs rise from single digits to more than $1{,}000$ over 4,000 steps. In its panel refresh, ProcrustesSOAP forms the narrower product $Z_1 = C_t Q_1$ with TF32 allowed and runs everything after it (Cholesky-QR, the overlap $M_o$, Polar Express, and the $I_k + \sym(S_0)$ factorization) in strict IEEE FP32.

\section{ProcrustesSOAP Acceptance Test and Polar Iteration}
\label{app:procrustes_details}

\Cref{alg:procrustes} in \cref{sec:procrustes} lists the top-$k$ panel refresh and the $O(mnk)$ transport of $(M', V')$. This appendix states and derives the acceptance test that the algorithm refers to, and explains the choice of polar iteration. Matrices of the same shape are processed as one batch, and the test is applied to each matrix separately.

\paragraph{Acceptance test.}
Under exact $U_1 \in \Stiefel(d, k)$, $Q_1, Q_2$ orthonormal, and $R_p \in O(k)$, $U_1^\top P_c = I_k + M_o^\top R_p = I_k + S_0^\top$, so
\begin{align*}
  U_1^\top Q_{2,\mathrm{new}}
  &= U_1^\top Q_2 - (I_k + S_0^\top) (I_k + \sym S_0)^{-1} X^\top \\
  &= \big(I_k - (I_k + S_0^\top)(I_k + \sym S_0)^{-1}\big) X^\top
   = -\tfrac{1}{2}(S_0^\top - S_0)(I_k + \sym S_0)^{-1} X^\top .
\end{align*}
Since $\opnorm{X} = \opnorm{Q_2^\top U_1} \le 1$, whenever $\sym(S_0) \succeq 0$ we have $\opnorm{(I_k + \sym S_0)^{-1}} \le 1$ and hence $\opnorm{U_1^\top Q_{2,\mathrm{new}}} \le \frac{1}{2}\opnorm{S_0 - S_0^\top} \le \frac{1}{2}\fnorm{S_0 - S_0^\top}$. At runtime, ProcrustesSOAP checks thin-QR and polar convergence, finiteness, $\min_i (S_0)_{ii} \ge -\tau_{\mathrm{orth}}$, Cholesky factorization of $I_k + \sym(S_0)$ (certifying $\lambda_{\min}(\sym S_0) > -1$), and $\frac{1}{2}\fnorm{S_0 - S_0^\top} < \tau_{\mathrm{orth}} = 10^{-2}$. A rejected matrix keeps $(Q_{\mathrm{old}}, M'_{\mathrm{old}}, V'_{\mathrm{old}})$ until the next full orthogonalization.

\paragraph{Why a step-varying polar iteration in FP32.}
The singular values of $M_o = Q_1^\top U_1$ are the principal-angle cosines $\sigma_i = \cos\theta_i \in [0, 1]$ between the old and new leading eigenspaces. We measured them in the first 1,000 steps of a 124M ProcrustesSOAP run ($d = 768$, $k = 96$, $10{,}560$ panel refreshes; this run is a probe and not a table row). The median singular value is $0.995$ and $88\%$ lie in $[0.93, 1]$; over the first 244 steps, mostly warmup, the figures are $0.987$ and $75\%$. The smallest singular value of a refresh has median $0.74$. About $1\%$ of refreshes contain singular values below $0.1$ (six of them at the median) and $0.4\%$ contain at least one below $10^{-2}$; the smallest observed is $3.5\times 10^{-4}$. These near-zero values are produced by the arithmetic and not by the subspaces: recomputing the overlap in FP64 from the same stored $C_t$ and $Q_{\mathrm{old}}$ gives none below $0.13$, and over the first 244 steps none remains when only the panel product $Z_1 = C_t Q_1$ is switched from TF32 to strict IEEE FP32. In 4,000-step 417M runs of two-sided ProcrustesSOAP with that product in strict FP32, no panel update was rejected, with either the 8-step iteration or a 5-step one designed only for singular values above $10^{-2}$, against 5 rejections (all in the polar step) in the corresponding TF32 run; development loss was $3.1817$ and $3.1818$ against $3.1826$ (\cref{tab:abl_tracking}). These are single-seed runs, and every other ProcrustesSOAP row in this paper uses the TF32 product, so in those runs the polar iteration must handle these inputs. A fixed-coefficient cubic Newton--Schulz iteration grows a singular value by at most $1.5\times$ per step, so five steps leave a singular value of $10^{-3}$ far from one. Fixed quintic coefficients tuned for speed do not converge accurately near one. Forming the Gram matrix in BF16 loses singular values below roughly $\sqrt{\epsilon_{\mathrm{bf16}}} \approx 0.088$. Polar Express~\citep{amsel2025polarexpress} uses minimax-optimal coefficients that change at each step, and with eight steps in FP32 it reaches a spectral error below $4 \times 10^{-5}$ for singular values down to $10^{-4}$.

\paragraph{Prescaling and step count.}
In exact arithmetic $\opnorm{M_o} \le 1$, but BF16 storage perturbs $\opnorm{Q_1}$ by about $3\times 10^{-3}$. Dividing $M_o$ by a scalar $c_{\mathrm{pre}} > 1$ guarantees $\opnorm{M_o / c_{\mathrm{pre}}} \le 1$ inside the iteration and leaves $R_p$ unchanged. The full-horizon 417M runs and the scaling benchmarks use 8 steps with $c_{\mathrm{pre}} = 1.01$ (24 matrix multiplications, designed for $[10^{-4}/1.01, 1.0005]$, $3.45\times 10^{-5}$ spectral error at $k=256$). Two earlier 4,000-step ablation rows used 10 steps with $c_{\mathrm{pre}} = 1.05$ (designed for $[10^{-5}/1.05, 1.0005]$); they are labelled in \cref{tab:abl_tracking}. The 5-step row of that table uses Polar Express coefficients designed for $[10^{-2}/1.01, 1.0005]$ with $c_{\mathrm{pre}} = 1.01$ (15 matrix multiplications) and was run only with the strict-FP32 panel product.

\section{Exact State Element and Byte Formulas}
\label{app:mem_formulas}

For each $m \times n$ matrix parameter we count stored elements $N_{\mathrm{state}}$ (any dtype) and bytes $B_{\mathrm{state}}$, omitting per-group scalars. Summing over the two axis indices $(d_1, d_2) = (m, n)$, write $\Sigma_2 = \sum_{j \in \{1,2\} : d_j \le d_{\mathrm{cap}}} d_j^2$ (so square matrices with $m = n \le d_{\mathrm{cap}}$ contribute $2 m^2$).
\begin{itemize}[leftmargin=1.5em,itemsep=1pt,topsep=3pt]
  \item \textbf{AdamW:} $N = 2mn$; $B = 8mn$ (FP32 $M, V$) or $4mn$ (BF16 $M, V$).
  \item \textbf{Factored-$V$ only ($P_L = P_R = I$):} $N = mn + (m + n)$; $B = 2mn + 4(m + n)$ (BF16 $M$; FP32 $v_{\mathrm{row}}, v_{\mathrm{col}}$).
  \item \textbf{Coupled KL-Shampoo (2-sided or 1-sided):} $N = mn + 3\Sigma_2$; $B = 2mn + 8\Sigma_2$ (BF16 $M$; per tracked axis FP32 $C$, BF16 $Q$, BF16 $P$). Adding the Factored-$V$ sandwich adds $m + n$ elements and $4(m + n)$ bytes.
  \item \textbf{Grafted Shampoo:} $N = 2mn + 3\Sigma_2$; $B = 4mn + 8\Sigma_2$ (BF16 $M, V$; per tracked axis FP32 $C$, BF16 $Q$, BF16 $P$).
  \item \textbf{2-sided SOAP (FP32):} $N = 2mn + 2m^2 + 2n^2$; $B = 4N$ (all FP32: world-frame $M$, rotated $V'$, $C_L, Q_L, C_R, Q_R$).
  \item \textbf{Batched BF16 SOAP (2-sided / 1-sided) and ProcrustesSOAP:} $N = 2mn + 2\Sigma_2$; $B = 4mn + 6\Sigma_2$ (BF16 $M', V'$; per tracked axis FP32 $C$, BF16 $Q$). One-sided uses $d_{\mathrm{cap}} = d_{\mathrm{model}}$; two-sided uses $d_{\mathrm{cap}} = \infty$.
  \item \textbf{CoreRes-SOAP (hybrid and dual-axis):} Axes with $d_j \le d_{\mathrm{small}}$ keep a dense factor (hybrid: $d_{\mathrm{small}} = d_{\mathrm{model}}$; dual-axis: $d_{\mathrm{small}} = 2r$). When both axes satisfy $d_j \le d_{\mathrm{small}}$, state matches batched 2-sided SOAP. For one wide axis $f > d_{\mathrm{small}}$ and narrow axis $a \le d_{\mathrm{small}}$, with $r' = \min(r, \max(8, \lfloor f/2 \rfloor))$ and $s = \min(f, r' + m_{\mathrm{ov}})$: $N = 2fa + 2r'a + 2a^2 + 2fs$, $B = 4fa + 4r'a + 6a^2 + 6fs$. For dual-axis when both $m, n > 2r$: $N = 2mn + 2r_L r_R + 2(m s_L + n s_R)$ and $B = 4mn + 4r_L r_R + 6(m s_L + n s_R)$.
  \item \textbf{SpikeFlat-KL:} For each axis of width $d$, set $r_d = \min(\mathrm{cap}(d), \max(1, \operatorname{round}(\rho d)), \lfloor d/2 \rfloor)$ (with $r_d \le d-1$) and $s_d = \min(d, r_d + m_{\mathrm{ov}})$ (uniform runs: $\mathrm{cap}(d) = r_{\mathrm{cap}}$; archived dual-cap runs: $w$ for $d > d_{\mathrm{model}}$ and $r$ otherwise; $\rho = 0.25$, or $0.5$ in 124M $r=384$ and archived 417M $r=768$). Then:
  \emph{Zero-$V$:} $N = mn + 2(m s_L + n s_R) + (r_L + r_R + 4)$, $B = 2mn + 6(m s_L + n s_R) + 4(r_L + r_R + 4)$;
  \emph{Factored-$V$:} adds $m + n$ elements and $4(m + n)$ bytes (FP32 $v_{\mathrm{row}}, v_{\mathrm{col}}$);
  \emph{Dense-$V$:} adds $mn$ elements and $2mn$ bytes (BF16 $V$).
\end{itemize}
Summing over each layer's unfused weights ($W_Q, W_O \in \R^{d\times d}$, $W_K, W_V \in \R^{d_{kv}\times d}$, $W_{\mathrm{up}}, W_{\mathrm{gate}} \in \R^{d_{\mathrm{ff}}\times d}$, $W_{\mathrm{down}} \in \R^{d\times d_{\mathrm{ff}}}$) and multiplying by depth reproduces measured tensor sizes across all $100$ measured training and systems-benchmark arms (these include archived Muon runs that we do not report, with $N = mn$) to within $0.0004\%$ relative error (at 70B: $166.66$\,GiB for Factored-$V$ SpikeFlat-KL $r=512$ vs.\ $255.00$\,GiB BF16 AdamW and $510.00$\,GiB FP32 AdamW).

\section{Model Presets and Hyperparameters}
\label{app:hparams}

\Cref{tab:hparams} lists the model presets, training schedules, and matrix learning rates for all runs.

\begin{table}[ht]
\centering
\footnotesize
\setlength{\tabcolsep}{4.0pt}
\renewcommand{\arraystretch}{1.15}
\caption{\textbf{FineWeb-Edu model presets, training schedules, and matrix learning rates.} Settings shared by all runs are listed in the text of \cref{app:hparams}.}
\label{tab:hparams}
\begin{tabular}{@{}lccccccccc@{}}
\toprule
Preset & Params & $d_{\mathrm{model}}$ & Depth & Heads / KV & $d_{\mathrm{ff}}$ & Batch (tok/step) & Warmup & Steps & Tokens \\
\midrule
124M & 123.55M & 768 & 12 & 12 / 12 & 2048 & $128 \times 1024 = 131\text{k}$ & 200 & 16,800 & 2.202B \\
417M & 416.97M & 1536 & 12 & 16 / 16 & 4096 & $128 \times 1024 = 131\text{k}$ & 500 & 32,000 & 4.194B \\
417M abl. & 416.97M & 1536 & 12 & 16 / 16 & 4096 & $128 \times 1024 = 131\text{k}$ & 200 & 4,000 & 524M \\
915M wide & 914.73M & 4096 & 4 & 32 / 8 & 11008 & $64 \times 1024 = 65\text{k}$ & 120 & 1,500 & 98.3M \\
\bottomrule
\end{tabular}

\vspace{0.6em}
\begin{tabularx}{\linewidth}{@{}l>{\raggedright\arraybackslash}X@{}}
\toprule
Experiment & Matrix learning rate \\
\midrule
124M & AdamW $1.4\mathrm{e}{-3}$; Grafted Shampoo, Dense and 1-sided Coupled KL-Shampoo, 2-sided SOAP $2.0\mathrm{e}{-3}$; 1-sided SOAP $2.5\mathrm{e}{-3}$; SpikeFlat-KL (Factored-$V$, $r \in \{192, 384\}$) $2.4\mathrm{e}{-3}$ \\
417M & AdamW $6.0\mathrm{e}{-4}$; 2-sided SOAP $1.8\mathrm{e}{-3}$ (grid choice) and $2.5\mathrm{e}{-3}$ (Track~I reference); Dense Coupled KL-Shampoo $0.9\mathrm{e}{-3}$ (Track~II reference), $1.8\mathrm{e}{-3}$ (grid choice), with controls at $1.3\mathrm{e}{-3}$ and $2.5\mathrm{e}{-3}$; 1-sided Coupled KL-Shampoo $1.8\mathrm{e}{-3}$ (controls at $1.3\mathrm{e}{-3}$ and $2.5\mathrm{e}{-3}$, \cref{tab:kl_lr_control}); CoreRes-SOAP $1.8\mathrm{e}{-3}$; 1-sided SOAP, 1-sided ProcrustesSOAP (8 polar steps), SpikeFlat-KL (Factored-$V$, $r \in \{256, 384\}$) $1.6\mathrm{e}{-3}$ \\
417M abl. & Nominal $2.0\mathrm{e}{-3}$; R3 $1.4\times$ control $2.8\mathrm{e}{-3}$; dual-axis CoreRes sweep $\{8\mathrm{e}{-4}, 1.2\mathrm{e}{-3}, 2.0\mathrm{e}{-3}, 2.8\mathrm{e}{-3}, 4.2\mathrm{e}{-3}\}$; Factored-$V$ identity sweep $\{4.5\mathrm{e}{-4}, 8\mathrm{e}{-4}, 1.4\mathrm{e}{-3}, 2.0\mathrm{e}{-3}\}$; 1-sided Coupled KL-Shampoo sweep $\{1.6\mathrm{e}{-3}, 2.0\mathrm{e}{-3}, 2.5\mathrm{e}{-3}\}$ \\
915M wide & $1.2\mathrm{e}{-3}$ for all rows \\
\bottomrule
\end{tabularx}
\end{table}

\paragraph{Shared settings.}
All models are GPT-style Transformers~\citep{vaswani2017attention} with rotary position embeddings~\citep{su2021roformer}, SwiGLU MLPs~\citep{shazeer2020glu}, RMSNorm~\citep{zhang2019root}, QK-RMSNorm~\citep{dehghani2023scaling}, tied embeddings~\citep{press2016using}, and FlashAttention~\citep{dao2023flashattention2}; the 915M model and the 1.2B--70B systems presets use grouped-query attention~\citep{ainslie2023gqa}. Each optimizer update uses the gradient of the full batch in \cref{tab:hparams}: it is accumulated over microbatches of $4$--$16$ sequences and, in multi-GPU runs, averaged over up to 8 GPUs, and every optimizer statistic is computed from the accumulated gradient. ``Steps'' counts optimizer updates. All runs use sequence length $1024$, BF16 autocast, global gradient-norm clipping at $1.0$, cosine decay to $0.1\times$ peak LR, and matrix weight decay $0.10$ ($0$ on embeddings/RMSNorm). Auxiliary parameters use fused FP32 AdamW with $\beta=(0.9, 0.999)$ and LR $1.0\mathrm{e}{-3}$ (124M), $6.0\mathrm{e}{-4}$ (417M), or $4.0\mathrm{e}{-4}$ (915M). Matrix groups use $\beta_1=\beta_2=\beta_{\mathrm{shampoo}}=0.95$. Grafted Shampoo uses Adam grafting, BCGS2 refreshes every 5 steps, $d_{\mathrm{cap}}=1536$ (124M) or $10{,}000$ (417M 4k), and $-1/4$ (two-sided) or $-1/2$ (one-sided) powers. All main-table 124M runs share a uniform 200-step warmup.

\paragraph{Coupled KL-Shampoo and SpikeFlat-KL constants.}
Both methods use the bias correction $b_C = 1 - \beta_C^t$ and the relative ridge $\delta = 10^{-3}\,\tr(C / b_C)/d + 10^{-12}$ (for SpikeFlat-KL, with the scalar trace $\widehat{\tr}$ in place of $\tr(C)$), a per-matrix RMS cap $\tau_{\mathrm{rms}} = 1$, and scale balancing before every refresh. Dense Coupled KL-Shampoo refreshes every 5 steps. SpikeFlat-KL refreshes every step for the first 15 steps and every 2 steps afterwards, uses oversampling $32$, and guards the factored variance estimate with $\max(\operatorname{mean}(\hat v_{\mathrm{row}}), 10^{-30})$. Its first step does not update $W$: it initializes the thin bases, sketches, and whiteners from a reduced SVD and an equal blend of the identity and the gradient covariance. Sketch orthogonalization uses three-pass shifted Cholesky-QR in strict IEEE FP32, with a Householder QR fallback that was never triggered in any SpikeFlat-KL training run.

\FloatBarrier
\section{Additional Results}
\label{app:per_seed}

\begin{figure}[ht!]
  \centering
  \includegraphics[width=0.92\textwidth]{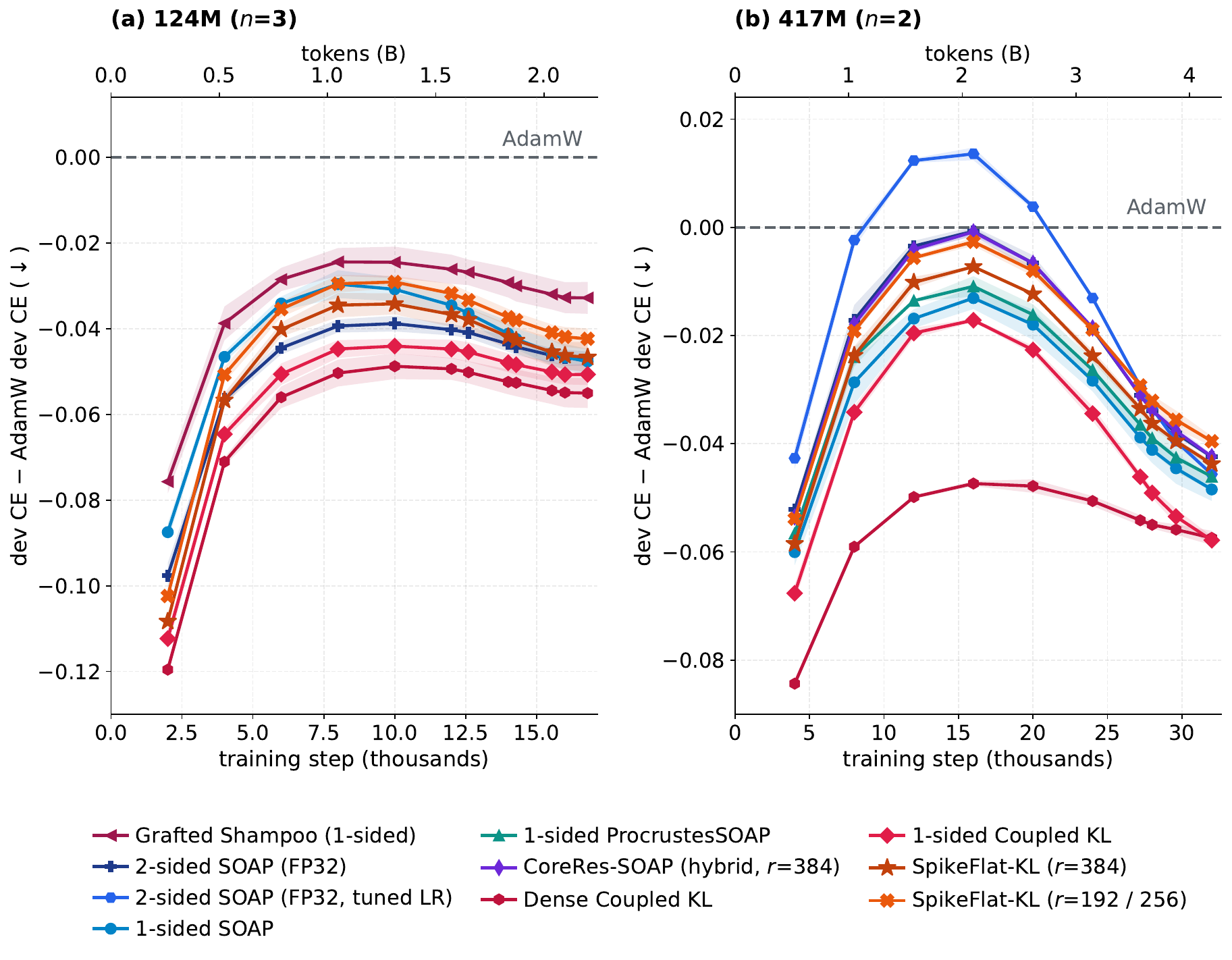}
  \caption{\textbf{Development loss relative to AdamW during training.} Each curve is the seed-mean development CE minus AdamW's at the same step (lower is better); shading is $\pm 1$ SD of the matched-seed differences ($n=3$ at 124M, $n=2$ at 417M). At 417M the Dense Coupled KL curve is the Track~II reference row (learning rate $0.9\mathrm{e}{-3}$, about half that of the other rows); its mid-run lead follows from the lower rate (see text).}
  \label{fig:convergence}
\end{figure}

This appendix collects the convergence curves (\cref{fig:convergence}), the SOAP implementation and tracking ablations (\cref{tab:abl_tracking}), the full-horizon learning-rate control for coupled KL-Shampoo (\cref{tab:kl_lr_control}), the timing detail behind the main tables (\cref{tab:timing_app}), the preliminary 915M run (\cref{tab:wide_app}), the SpikeFlat-KL sketch-transport variants (\cref{tab:transport_app}), and per-seed results (\cref{tab:per_seed,tab:per_seed_417m}).

\paragraph{Loss during training.}
At 417M every second-order method is $0.04$--$0.08$ nats ahead of AdamW at step 4,000; by step 16,000 the lead has shrunk to $0.017$ nats or less for every method except the dense coupled reference, and it is $0.040$--$0.058$ nats at the end (\cref{fig:convergence}). Tuned two-sided SOAP is the extreme case, $0.014$ nats \emph{behind} AdamW at step 16,000 and $0.046$ ahead at step 32,000. The 124M curves have the same shape with a shallower dip. Among the SOAP variants the mid-run ordering follows the matrix learning rate, with lower rates ahead, but we have not isolated the cause. The dense coupled method shows the same pattern most clearly: at step 16,000 its $0.9\mathrm{e}{-3}$, $1.3\mathrm{e}{-3}$ and $1.8\mathrm{e}{-3}$ runs lead AdamW by $0.047$, $0.030$ and $0.011$ nats, yet the three finish within $0.004$ nats of each other. Mid-run position, and with it the time to reach AdamW's loss, therefore reflects the learning rate as much as the method, and the dense curve in \cref{fig:convergence}, which runs at about half the rate of the other rows, should be read with that in mind.

\paragraph{Full-horizon learning-rate control for coupled KL-Shampoo.}
The 417M learning rates were first chosen on 1,500- and 4,000-step runs, where higher rates do better than they do at full length. We therefore reran the dense and one-sided methods for the full 32,000 steps at $1.3\mathrm{e}{-3}$ and $2.5\mathrm{e}{-3}$, and the dense method also at $0.9\mathrm{e}{-3}$, on the same two seeds as the $1.8\mathrm{e}{-3}$ runs (\cref{tab:kl_lr_control}). The one-sided method is best at $1.8\mathrm{e}{-3}$ on both seeds. The dense method improves with every step down in rate and is best at $0.9\mathrm{e}{-3}$ on both seeds, by $0.0018$ and $0.0005$ nats of held-out loss over $1.3\mathrm{e}{-3}$; that row is the Track~II reference in \cref{tab:417m}. Since $0.9\mathrm{e}{-3}$ is the lowest rate we ran, the dense optimum is not bracketed from below, but the curve is flattening: successive steps down from $2.5\mathrm{e}{-3}$ gain $0.0035$, $0.0027$ and $0.0012$ nats on the seed mean. We also reran the first 4,000 steps of one archived $1.8\mathrm{e}{-3}$ run of each method under the full 32,000-step schedule; both reproduce the archived development loss at step 4,000 exactly ($3.3006$ dense, $3.2901$ one-sided), so the control runs and the archived runs can be compared directly.

\input{sections/tab_kl_lr_control_generated}
\input{sections/tab_abl_tracking_generated}
\input{sections/tab_timing_appendix_generated}
\input{sections/tab_wide_appendix_generated}
\input{sections/tab_transport_appendix_generated}

\paragraph{Sketch transport in SpikeFlat-KL.}
At each refresh SpikeFlat-KL re-expresses its sketch in the new basis by projection (\cref{lem:transport}). We tested two alternatives: a Nystr\"om form of the transport, which uses the $s \times s$ core $Q^\top Y$ and returns the trace it does not capture to the flat tail, and a Rayleigh--Ritz rotation of the new basis by the eigenvectors of $\sym(U^\top Y_{\mathrm{new}})$. In a 300-step 124M probe that keeps exact coupled covariances $C$ for six factors ($r = 192$), the Nystr\"om transport lowers the mean relative sketch error $\|Y - CQ\|_F / \|CQ\|_F$ from $16.6\%$ to $3.1\%$, and either change removes the indefinite cores $\sym(Q^\top Y)$ seen with projection ($62$ of $840$ snapshots). At 417M and 4,000 steps none of the three variants lowers development loss (\cref{tab:transport_app}: $+0.0006$ to $+0.0024$ nats), and optimizer time rises $1.3$--$3.9\times$. In these single-seed runs neither change narrows SpikeFlat-KL's gap to the dense method, and every other row uses projection.

\paragraph{Note on the acceptance test (417M stepwise ablation).}
\label{app:legacy_guard}
An earlier 417M 4,000-step ProcrustesSOAP run used an unnormalized row-sum check, $\|S_0 - S_0^\top\|_\infty < 10^{-2}$, on one GPU. It rejected $111$ panel updates ($0$ QR repairs) and reached $3.1832$ development CE. With the Frobenius bound $\frac{1}{2}\|S_0 - S_0^\top\|_F < 10^{-2}$ (4 GPUs, same global batch) no update was rejected ($1$ QR repair, $3.1815$ development CE; \cref{tab:abl_tracking}). We attribute the drop in rejections to the changed test. The $0.0017$ difference in loss is observational, because the two runs also differ in reduction order across GPU counts.

\input{sections/appendix_per_seed_generated}

\FloatBarrier
\section{Notation Summary and Implementation Mapping}
\label{app:notation}

\Cref{tab:notation,tab:impl} collect the notation and map each method and numerical constant to the code. BCGS2 is two-pass block classical Gram--Schmidt, and sCholQR3 is three-pass shifted Cholesky-QR.

\begin{table}[ht]
\centering
\scriptsize
\setlength{\tabcolsep}{3.5pt}
\renewcommand{\arraystretch}{1.12}
\caption{\textbf{Mathematical notation.}}
\label{tab:notation}
\begin{tabularx}{\linewidth}{@{}l>{\raggedright\arraybackslash}Xl>{\raggedright\arraybackslash}X@{}}
\toprule
Symbol & Meaning & Symbol & Meaning \\
\midrule
$t$; $P_{\mathrm{mat}}$ & Step index; 2D matrix parameter count & $r, w, m_{\mathrm{ov}}, s$ & Rank cap, archived wide cap, oversampling ($32$), width \\
$W, G_t \in \R^{m \times n}$ & Weight matrix and gradient & $Y, Q; \mathcal{T}_Y$ & Running sketch, thin basis, sketch transport \\
$C_L, C_R, C_t$ & FP32 covariance accumulators & $\theta_{\max}$ & Largest principal angle between thin bases \\
$Q_L, Q_R, q_i$ & Orthonormal bases; $i$th column & $H_t; H_v$ & Sketch input gradient; $V^{-1/4}$ sandwich factor \\
$\Stiefel(d, k)$ & Stiefel manifold $\{Q^\top Q = I_k\}$ & $\beta_C, b_C; \widehat{\tr}; \gamma$ & Sketch EMA/bias corr., scalar trace, scale-balancing factor \\
$M', V'; M, V$ & Moments in the rotated basis (SOAP) vs.\ in parameter coordinates (KL) & $\ell_i; \bar\lambda_\perp, \bar\lambda_\perp^\star$ & Leading Rayleigh eigenvalues; tail level \& KL opt. \\
$T_L, T_R, T$ & Basis overlaps $Q_{\mathrm{new}}^\top Q_{\mathrm{old}}$ & $\delta; w_i, w_\perp; P_L, P_R$ & Ridge; spike/tail gains; coupled whiteners \\
$d_{\mathrm{cap}}$ & Largest axis with a basis ($d_{\mathrm{model}}$ if one-sided) & $A, B$ & $P_R \otimes P_L$ and $\diag(\operatorname{vec}((\sqrt{\hat V_t}+\epsilon)^{-1}))$ \\
$\Delta_{\mathrm{full}}, \Delta_{\mathrm{panel}}, \Delta_{\mathrm{reset}}$ & Refresh periods ($10, 10, 50$) & $S, S_\star, H_{\mathrm{eff}}$ & $B^{1/2} A B^{1/2}$, $(BA^2B)^{1/2}$, $B^{-1}A^{-2}B^{-1}$ \\
$k; Q_1, Q_2; \alpha_i$ & Panel width, head/tail, row-sum score & $\tau_{\mathrm{rms}}; \eta, \lambda_{\mathrm{wd}}$ & RMS cap ($1$); learning rate, weight decay \\
$U_1, M_o, R_p, S_0$ & New panel, overlap, polar factor, $R_p^\top M_o$ & $\tau_{\mathrm{orth}}$ & Procrustes guard tolerance ($10^{-2}$) \\
$X, W_1, P_c, d_{\mathrm{tail}}$ & Tail overlap, solve, completion, diagonal & $N_{\mathrm{state}}, B_{\mathrm{state}}, \Sigma_2$ & State elements, bytes, $\sum_{d_j \le d_{\mathrm{cap}}} d_j^2$ \\
\bottomrule
\end{tabularx}
\end{table}

\begin{table}[ht]
\centering
\scriptsize
\setlength{\tabcolsep}{3.5pt}
\renewcommand{\arraystretch}{1.12}
\caption{\textbf{Implementation and reproducibility mapping.} Files are relative to the repository root.}
\label{tab:impl}
\begin{tabularx}{\linewidth}{@{}>{\raggedright\arraybackslash}p{0.27\linewidth}>{\raggedright\arraybackslash}X@{}}
\toprule
Paper name & Implementation \\
\midrule
2-sided SOAP (FP32) & \texttt{RegularFP32SOAP} (\texttt{train\_fineweb.py}); Householder refresh every 10 steps \\
1-sided / 2-sided SOAP (BF16) & \texttt{TurboOneSidedSOAP} (\texttt{train\_fineweb.py}); $d_{\mathrm{cap}}$ = \texttt{max\_precond\_dim}; tangent control: \texttt{qr\_backend='tangent\_ns1'} \\
ProcrustesSOAP & \texttt{ProcrustesSOAP} (\texttt{procrustes\_soap.py}); \texttt{procrustes\_panel\_guarded}; $\Delta_{\mathrm{panel}}=10$, $\Delta_{\mathrm{reset}}=50$; scores: row sums of $V'$; tail rotation \texttt{explorer\_frac=0.0} in all table rows except the ``$+\,25\%$ tail rot.'' rows of \cref{tab:abl_tracking,tab:wide_app} (\texttt{0.25}); panel product \texttt{tf32\_z1=True} except the strict-FP32 $Z_1$ rows of \cref{tab:abl_tracking} \\
CoreRes-SOAP & \texttt{SubspaceCoreResSOAP} (\texttt{train\_fineweb.py}); hybrid (\texttt{coreres\_small\_dim=d\_model}) or dual-axis (\texttt{0}) \\
SpikeFlat-KL & \texttt{SpikeFlatKLShampoo} (\texttt{spikeflat\_kl.py}); uniform (\texttt{wide\_rank\_cap=0}) or archived wide cap (\texttt{WideCapSpikeFlatKL}); \texttt{sandwich\_mode} $\in \{\texttt{factored}, \texttt{dense}, \texttt{none}\}$; identity control \texttt{identity\_whiteners=True}; \texttt{warmup\_refresh\_steps=15}, \texttt{refresh\_freq=2}; \texttt{sketch\_transport='proj'}, \texttt{use\_ritz=False} except in \cref{tab:transport_app} \\
Coupled KL / Grafted Shampoo & \texttt{WarmShampoo} (\texttt{variant='kl'} with $\gamma$ balance, optional \texttt{sandwich\_mode='factored'}, 2-sided or 1-sided \texttt{max\_precond\_dim}; or \texttt{variant='graft'}, \texttt{refresh\_freq=5}) (\texttt{train\_fineweb.py}) \\
Polar Express & \texttt{polar\_pe8\_guarded} (8 steps, prescale $1/1.01$), \texttt{polar\_pe10\_guarded} (10 steps, prescale $1/1.05$), and \texttt{polar\_pe5\_guarded} (5 steps, prescale $1/1.01$) \\
Strict IEEE FP32 & \texttt{torch.backends.cuda.matmul.allow\_tf32=False} inside Cholesky-QR Gram formation, the full-width BCGS2 power step, and all of the ProcrustesSOAP panel stage after $Z_1$ (Cholesky-QR, $M_o$, Polar Express, the $I_k + \sym(S_0)$ factorization); TF32 Tensor Cores elsewhere, including the panel product $Z_1 = C_t Q_1$ \\
BCGS2 + sCholQR3 refresh & Single-graph compiled 8 panels ($h \approx d/8$); norm floor $10^{-30}$; sCholQR3 shifts $(\max(10^{-5}, 2.5\times 10^{-7}\sqrt{d}\,h), 10^{-6}, 0)$; batched end-of-refresh check $\|Q^\top Q - I\|_\infty < 10^{-2}$; fallback \texttt{torch.linalg.qr}; cold start \texttt{torch.linalg.eigh} \\
Compilation \& splits & \texttt{torch.compile}~\citep{ansel2024pytorch} ($0$ graph breaks across all runs); \texttt{dev.bin} / \texttt{sealed\_test.bin} ($4{,}096$ windows, scored in-memory, $0$ saved checkpoints) \\
Benchmarks \& tables & \texttt{benchmarks/bench\_paper\_systems.py} $\to$ \texttt{systems\_bench\_steady\_20261212/systems\_summary.json} (1-sided Coupled KL-Shampoo rows: the \texttt{20261213} rerun); \texttt{build\_stats\_and\_tables.py} $\to$ \texttt{stats\_manifest.json}; probes: \texttt{benchmarks/probe\_panel\_overlap\_sv.py} $\to$ \texttt{reports/panel\_overlap\_probe\_20261212/}, \texttt{benchmarks/probe\_spikeflat\_transport.py} $\to$ \texttt{reports/spikeflat\_transport\_probe\_20261213/} \\
\bottomrule
\end{tabularx}
\end{table}

%% file: sections/tab_kl_lr_control_generated.tex

\begin{table}[t]
\centering
\footnotesize
\setlength{\tabcolsep}{5.0pt}
\renewcommand{\arraystretch}{1.12}
\caption{\textbf{Full-horizon learning-rate control for coupled KL-Shampoo at 417M} (32{,}000 steps, seeds 206 and 207). Dev and held-out CE are seed means ($\pm$ SD); $\Delta$: paired held-out difference to the same method at $1.8\mathrm{e}{-3}$, the rate chosen on short runs (evaluation SE in brackets). The 1-sided method is best at $1.8\mathrm{e}{-3}$ on both seeds and was not run at $0.9\mathrm{e}{-3}$. The dense method is best at $0.9\mathrm{e}{-3}$ on both seeds, the lowest rate tested, so its optimum is not bracketed from below; its held-out gain per step down in rate shrinks from $0.004$ to $0.003$ to $0.001$. Per-seed values are in \Cref{tab:per_seed_417m}.}
\label{tab:kl_lr_control}
\begin{tabularx}{\linewidth}{@{}>{\raggedright\arraybackslash}Xcccc@{}}
\toprule
Method & \shortstack{Matrix\\learning rate} & Dev CE & Held-out CE & \shortstack{$\Delta$ vs.\\$1.8\mathrm{e}{-3}$} \\
\midrule
Dense Coupled KL-Shampoo & $0.9\mathrm{e}{-3}$ & \textbf{2.7979}\,{\scriptsize$\pm$0.0015} & 2.7648\,{\scriptsize$\pm$0.0007} & $-0.0038$\,{\scriptsize[0.0004]} \\
 & $1.3\mathrm{e}{-3}$ & 2.7991\,{\scriptsize$\pm$0.0012} & 2.7660\,{\scriptsize$\pm$0.0016} & $-0.0027$\,{\scriptsize[0.0003]} \\
 & $1.8\mathrm{e}{-3}$ & 2.8011\,{\scriptsize$\pm$0.0029} & 2.7686\,{\scriptsize$\pm$0.0027} & ref. \\
 & $2.5\mathrm{e}{-3}$ & 2.8049\,{\scriptsize$\pm$0.0003} & 2.7722\,{\scriptsize$\pm$0.0000} & $+0.0035$\,{\scriptsize[0.0003]} \\
\midrule
1-sided Coupled KL-Shampoo & $1.3\mathrm{e}{-3}$ & 2.8008\,{\scriptsize$\pm$0.0039} & 2.7676\,{\scriptsize$\pm$0.0036} & $+0.0028$\,{\scriptsize[0.0003]} \\
 & $1.8\mathrm{e}{-3}$ & \textbf{2.7975}\,{\scriptsize$\pm$0.0009} & 2.7647\,{\scriptsize$\pm$0.0000} & ref. \\
 & $2.5\mathrm{e}{-3}$ & 2.8040\,{\scriptsize$\pm$0.0013} & 2.7712\,{\scriptsize$\pm$0.0015} & $+0.0064$\,{\scriptsize[0.0003]} \\
\bottomrule
\end{tabularx}
\end{table}

%% file: sections/tab_abl_tracking_generated.tex

\begin{table}[t]
\centering
\footnotesize
\setlength{\tabcolsep}{3.2pt}
\renewcommand{\arraystretch}{1.12}
\caption{\textbf{SOAP implementation and tracking ablations (Parts A and B).} 417M, 4{,}000 steps, development split, seed 206, matrix learning rate $2.0\mathrm{e}{-3}$ unless a row states otherwise. Each block reports the paired per-window difference to its own reference row (block-bootstrap SE over 1{,}024 windows). Repairs: rejected panel updates / Householder QR fallbacks / sketch fallbacks. One GPU except $^\ddagger$4 GPUs with the same global batch. The two strict-FP32 $Z_1$ rows were run four days after the row above them, from a later revision of the optimizer code.}
\label{tab:abl_tracking}
\begin{tabularx}{\linewidth}{@{}>{\raggedright\arraybackslash}Xcccccc@{}}
\toprule
Configuration & \shortstack{Dev\\CE $\downarrow$} & \shortstack{$\Delta$ vs.\ block\\reference (SE)} & \shortstack{Elements\\($\times P_{\mathrm{mat}}$)} & \shortstack{Bytes\\(B/p)} & \shortstack{Opt\\(ms)} & Repairs \\
\midrule
\multicolumn{7}{@{}l}{\textit{Part A: stepwise SOAP implementation and panel-refresh checks (reference: R0)}} \\
R0: 2-sided SOAP (FP32, perm.\ $V$) & 3.1803 & ref. & 7.39$\times$ & 29.6 & 350.9 & 0/0/0 \\
R1: + overlap $V$ transport & 3.1804 & $+0.0001$ (0.0007) & 7.39$\times$ & 29.6 & 367.5 & 0/0/0 \\
R2: + BF16 $(M, V, Q)$, FP32 $C$ & 3.1803 & 0.0000 (0.0006) & 7.39$\times$ & 20.2 & 272.6 & 0/0/0 \\
R3: + batched block orthogonalization & 3.1811 & $+0.0009$ (0.0007) & 7.39$\times$ & 20.2 & 159.8 & 0/8/0 \\
R4: + drop MLP-axis factor (1-sided SOAP) & 3.1756 & $-0.0047$ (0.0007) & 3.83$\times$ & 9.5 & 58.0 & 0/7/0 \\
Control: R3 at $1.4\times$ LR ($2.8\mathrm{e}{-3}$) & 3.1746 & $-0.0057$ (0.0006) & 7.39$\times$ & 20.2 & 164.3 & 0/10/0 \\
2-sided ProcrustesSOAP (10 polar steps)$^\ddagger$ & 3.1815 & $+0.0012$ (0.0006) & 7.39$\times$ & 20.2 & 96.0 & 0/1/0 \\
2-sided ProcrustesSOAP + 25\% tail rot.$^\ddagger$ & 3.1847 & $+0.0044$ (0.0006) & 7.39$\times$ & 20.2 & 97.0 & 2/0/0 \\
2-sided ProcrustesSOAP (8 polar steps) & 3.1826 & $+0.0023$ (0.0007) & 7.39$\times$ & 20.2 & 95.9 & 5/0/0 \\
\quad with strict-FP32 $Z_1$ (8 polar steps) & 3.1817 & $+0.0014$ (0.0008) & 7.39$\times$ & 20.2 & 94.4 & 0/0/0 \\
\quad with strict-FP32 $Z_1$ (5 polar steps) & 3.1818 & $+0.0015$ (0.0007) & 7.39$\times$ & 20.2 & 95.9 & 0/1/0 \\
\midrule
\multicolumn{7}{@{}l}{\textit{Part B: warm-started subspace iteration vs.\ a clamped tangent update (reference: R4)}} \\
R4: + drop MLP-axis factor (1-sided SOAP) & 3.1756 & ref. & 3.83$\times$ & 9.5 & 58.0 & 0/7/0 \\
1-sided SOAP, tangent update every 2 steps & 3.2102 & $+0.0346$ (0.0008) & 3.83$\times$ & 9.5 & 117.2 & 0/0/0 \\
1-sided SOAP, tangent update every 10 steps & 3.2256 & $+0.0500$ (0.0009) & 3.83$\times$ & 9.5 & 51.5 & 0/0/0 \\
\bottomrule
\end{tabularx}
\end{table}

%% file: sections/tab_timing_appendix_generated.tex

\begin{table}[t]
\centering
\footnotesize
\setlength{\tabcolsep}{4.0pt}
\renewcommand{\arraystretch}{1.12}
\caption{\textbf{Optimizer timing detail behind \Cref{tab:124m,tab:417m}} (unloaded 1-GPU steady state, batch 128, after 20 warmup steps). Ordinary: median optimizer time on steps without a basis refresh; Refresh: median on refresh steps (for ProcrustesSOAP four of every five are panel refreshes, so this is a panel refresh; the full reset is counted in the mean); Mean: average over a full refresh cycle; Fwd+bwd: preset median forward+backward time; Est.\ step $=$ Fwd+bwd $+$ Mean. The 1-sided Coupled KL-Shampoo rows come from a rerun of the benchmark one day later on the same GPU model; optimizer means of rows measured in both runs agree within $0.5\%$ at 417M and within $5\%$ (at most $2.3$\,ms) at 124M.}
\label{tab:timing_app}
\begin{tabularx}{\linewidth}{@{}>{\raggedright\arraybackslash}Xccccc@{}}
\toprule
Optimizer & \shortstack{Ordinary\\(ms)} & \shortstack{Refresh\\(ms)} & \shortstack{Mean\\(ms)} & \shortstack{Fwd+bwd\\(ms)} & \shortstack{Est.\ step\\(ms)} \\
\midrule
\multicolumn{6}{@{}l}{\textit{124M}} \\
AdamW (FP32) & 2.9 & --- & 3.0 & 1192 & 1195 \\
2-sided SOAP (FP32) & 69.4 & 759.5 & 139.2 & 1192 & 1331 \\
1-sided SOAP & 6.2 & 100.5 & 15.6 & 1192 & 1207 \\
Dense Coupled KL-Shampoo & 10.7 & 175.8 & 45.6 & 1192 & 1237 \\
1-sided Coupled KL-Shampoo & 5.7 & 68.4 & 20.7 & 1192 & 1212 \\
Grafted Shampoo (1-sided) & 12.3 & 75.6 & 25.9 & 1192 & 1217 \\
SpikeFlat-KL (Fact.-$V, r=384$) & 12.8 & 48.7 & 30.9 & 1192 & 1222 \\
SpikeFlat-KL (Fact.-$V, r=192$) & 11.7 & 25.7 & 20.0 & 1192 & 1212 \\
\midrule
\multicolumn{6}{@{}l}{\textit{417M}} \\
AdamW (FP32) & 8.0 & --- & 8.0 & 2518 & 2526 \\
2-sided SOAP (FP32) & 155.7 & 2209 & 361.0 & 2518 & 2879 \\
1-sided SOAP & 32.4 & 262.6 & 55.5 & 2518 & 2574 \\
1-sided ProcrustesSOAP & 32.3 & 97.5 & 42.5 & 2518 & 2561 \\
CoreRes-SOAP (hybrid, $r=384$) & 45.5 & 318.1 & 72.6 & 2518 & 2591 \\
Dense Coupled KL-Shampoo & 67.3 & 1065 & 266.6 & 2518 & 2785 \\
1-sided Coupled KL-Shampoo & 28.9 & 249.1 & 77.5 & 2518 & 2596 \\
SpikeFlat-KL (Fact.-$V, r=384$) & 48.7 & 112.9 & 80.9 & 2518 & 2599 \\
SpikeFlat-KL (Fact.-$V, r=256$) & 41.2 & 80.0 & 60.6 & 2518 & 2579 \\
\bottomrule
\end{tabularx}
\end{table}

%% file: sections/tab_wide_appendix_generated.tex

\begin{table}[ht]
\centering
\footnotesize
\setlength{\tabcolsep}{3.2pt}
\renewcommand{\arraystretch}{1.14}
\caption{\textbf{915M wide-model preliminary ablation ($d_{\mathrm{model}}=4096$, $d_{\mathrm{ff}}=11008$, 1{,}500 steps, 2 GPUs, seed 206).} $\Delta$: paired per-window difference to 1-sided SOAP (block-bootstrap SE over 512 development windows); Repairs: rejected panel updates / Householder QR fallbacks / sketch fallbacks.}
\label{tab:wide_app}
\begin{tabularx}{\linewidth}{@{}>{\raggedright\arraybackslash}Xcccccc@{}}
\toprule
Configuration & \shortstack{Dev\\CE $\downarrow$} & \shortstack{$\Delta$ vs.\ 1-sided\\SOAP (SE)} & \shortstack{Elements\\($\times P_{\mathrm{mat}}$)} & \shortstack{Bytes\\(B/p)} & \shortstack{Opt\\(ms)} & Repairs \\
\midrule
1-sided SOAP & 3.7545 & ref. & 3.73$\times$ & 9.2 & 215.5 & 0/13/0 \\
1-sided ProcrustesSOAP & 3.7576 & $+0.0031$ (0.0011) & 3.73$\times$ & 9.2 & 155.3 & 0/1/0 \\
1-sided ProcrustesSOAP + 25\% tail rot. & 3.7589 & $+0.0044$ (0.0011) & 3.73$\times$ & 9.2 & 156.5 & 2/1/0 \\
CoreRes-SOAP (hybrid, $r=512$) & 3.7485 & $-0.0060$ (0.0011) & 4.00$\times$ & 9.9 & 265.5 & 1/10/0 \\
\bottomrule
\end{tabularx}
\end{table}

%% file: sections/tab_transport_appendix_generated.tex

\begin{table}[ht]
\centering
\footnotesize
\setlength{\tabcolsep}{3.2pt}
\renewcommand{\arraystretch}{1.12}
\caption{\textbf{SpikeFlat-KL sketch-transport variants (417M, 4{,}000 steps, seed 206, rank 256, factored $V$).} $\Delta$: paired per-window difference to the SpikeFlat-KL row of \Cref{tab:abl_lowrank} (block-bootstrap SE). Columns as in \Cref{tab:abl_tracking}.}
\label{tab:transport_app}
\begin{tabularx}{\linewidth}{@{}>{\raggedright\arraybackslash}Xcccccc@{}}
\toprule
Configuration & \shortstack{Dev\\CE $\downarrow$} & \shortstack{$\Delta$ vs.\ first\\row (SE)} & \shortstack{Elements\\($\times P_{\mathrm{mat}}$)} & \shortstack{Bytes\\(B/p)} & \shortstack{Opt\\(ms)} & Repairs \\
\midrule
SpikeFlat-KL (Fact.-$V, r=256$) & 3.1782 & ref. & 1.59$\times$ & 3.8 & 65.6 & 0/0/0 \\
\quad + Rayleigh--Ritz rotation & 3.1788 & $+0.0006$ (0.0005) & 1.59$\times$ & 3.8 & 227.6 & 0/0/0 \\
\quad + Nystr\"om sketch transport & 3.1806 & $+0.0024$ (0.0005) & 1.59$\times$ & 3.8 & 87.8 & 0/0/0 \\
\quad + Nystr\"om transport and Rayleigh--Ritz & 3.1802 & $+0.0020$ (0.0006) & 1.59$\times$ & 3.8 & 258.8 & 0/0/0 \\
\bottomrule
\end{tabularx}
\end{table}

%% file: sections/appendix_per_seed_generated.tex
\begin{table}[t]
\centering
\scriptsize
\setlength{\tabcolsep}{2.6pt}
\renewcommand{\arraystretch}{1.08}
\caption{\textbf{Per-seed results, 124M FineWeb-Edu (including archived variants).} FQ Dev CE: mean dev CE over the final training quarter; WS: number of GPUs; Repairs: rejected panel updates / Householder QR fallbacks / sketch fallbacks. Every run recorded zero compiler graph breaks. Archived rows ($^*$) record earlier dual-cap ($w=256$), Zero-$V$, and 400-step warmup runs omitted from \Cref{tab:124m}.}
\label{tab:per_seed}
\begin{tabularx}{\linewidth}{@{}>{\raggedright\arraybackslash}Xccccccc@{}}
\toprule
Optimizer & Seed & WS & \shortstack{Dev\\CE} & \shortstack{FQ Dev\\CE} & \shortstack{Held-Out CE\\(eval SE)} & \shortstack{State\\$\times P_{\mathrm{mat}}$ / MiB} & Repairs \\
\midrule
AdamW (FP32) & 206 & 1 & 3.1229 & 3.1441 & 3.0916 (0.0119) & 2.00$\times$ / 648 & 0/0/0 \\
AdamW (FP32) & 207 & 1 & 3.1197 & 3.1410 & 3.0877 (0.0119) & 2.00$\times$ / 648 & 0/0/0 \\
AdamW (FP32) & 208 & 1 & 3.1221 & 3.1430 & 3.0897 (0.0119) & 2.00$\times$ / 648 & 0/0/0 \\
2-sided SOAP (FP32) & 206 & 1 & 3.0749 & 3.0987 & 3.0431 (0.0120) & 7.39$\times$ / 2394 & 0/0/0 \\
2-sided SOAP (FP32) & 207 & 1 & 3.0746 & 3.0981 & 3.0425 (0.0121) & 7.39$\times$ / 2394 & 0/0/0 \\
2-sided SOAP (FP32) & 208 & 1 & 3.0741 & 3.0969 & 3.0413 (0.0120) & 7.39$\times$ / 2394 & 0/0/0 \\
1-sided SOAP & 206 & 1 & 3.0740 & 3.0997 & 3.0416 (0.0120) & 3.83$\times$ / 770 & 0/0/0 \\
1-sided SOAP & 207 & 1 & 3.0754 & 3.1008 & 3.0419 (0.0120) & 3.83$\times$ / 770 & 0/0/0 \\
1-sided SOAP & 208 & 1 & 3.0724 & 3.0977 & 3.0400 (0.0121) & 3.83$\times$ / 770 & 0/0/0 \\
Grafted Shampoo (1-sided) & 206 & 1 & 3.0898 & 3.1132 & 3.0581 (0.0121) & 4.75$\times$ / 918 & 0/2/0 \\
Grafted Shampoo (1-sided) & 207 & 1 & 3.0908 & 3.1141 & 3.0579 (0.0120) & 4.75$\times$ / 918 & 0/3/0 \\
Grafted Shampoo (1-sided) & 208 & 1 & 3.0857 & 3.1091 & 3.0533 (0.0121) & 4.75$\times$ / 918 & 0/1/0 \\
Dense Coupled KL-Shampoo & 206 & 1 & 3.0650 & 3.0884 & 3.0323 (0.0121) & 9.08$\times$ / 1908 & 0/0/0 \\
Dense Coupled KL-Shampoo & 207 & 1 & 3.0685 & 3.0913 & 3.0353 (0.0120) & 9.08$\times$ / 1908 & 0/0/0 \\
Dense Coupled KL-Shampoo & 208 & 1 & 3.0660 & 3.0887 & 3.0330 (0.0121) & 9.08$\times$ / 1908 & 0/0/0 \\
1-sided Coupled KL-Shampoo & 206 & 1 & 3.0704 & 3.0933 & 3.0377 (0.0121) & 3.75$\times$ / 756 & 0/0/0 \\
1-sided Coupled KL-Shampoo & 207 & 1 & 3.0719 & 3.0947 & 3.0389 (0.0121) & 3.75$\times$ / 756 & 0/0/0 \\
1-sided Coupled KL-Shampoo & 208 & 1 & 3.0704 & 3.0935 & 3.0380 (0.0122) & 3.75$\times$ / 756 & 0/0/0 \\
SpikeFlat-KL (Fact.-$V, r=384$) & 206 & 1 & 3.0727 & 3.0973 & 3.0404 (0.0121) & 2.72$\times$ / 580 & 0/0/0 \\
SpikeFlat-KL (Fact.-$V, r=384$) & 207 & 1 & 3.0765 & 3.1004 & 3.0426 (0.0120) & 2.72$\times$ / 580 & 0/0/0 \\
SpikeFlat-KL (Fact.-$V, r=384$) & 208 & 1 & 3.0755 & 3.1000 & 3.0425 (0.0120) & 2.72$\times$ / 580 & 0/0/0 \\
SpikeFlat-KL (Fact.-$V, r=192$) & 206 & 1 & 3.0788 & 3.1034 & 3.0470 (0.0120) & 1.93$\times$ / 387 & 0/0/0 \\
SpikeFlat-KL (Fact.-$V, r=192$) & 207 & 1 & 3.0801 & 3.1043 & 3.0471 (0.0120) & 1.93$\times$ / 387 & 0/0/0 \\
SpikeFlat-KL (Fact.-$V, r=192$) & 208 & 1 & 3.0788 & 3.1035 & 3.0462 (0.0120) & 1.93$\times$ / 387 & 0/0/0 \\
\midrule
SpikeFlat-KL (Dense-$V, r=192, w=256$)$^*$ & 206 & 1 & 3.0811 & 3.1060 & 3.0485 (0.0120) & 3.04$\times$ / 576 & 0/0/0 \\
SpikeFlat-KL (Dense-$V, r=192, w=256$)$^*$ & 207 & 1 & 3.0821 & 3.1065 & 3.0490 (0.0120) & 3.04$\times$ / 576 & 0/0/0 \\
SpikeFlat-KL (Dense-$V, r=192, w=256$)$^*$ & 208 & 1 & 3.0768 & 3.1019 & 3.0455 (0.0120) & 3.04$\times$ / 576 & 0/0/0 \\
SpikeFlat-KL (Zero-$V, r=384$)$^*$ & 206 & 1 & 3.0719 & 3.0970 & 3.0388 (0.0120) & 2.72$\times$ / 579 & 0/0/0 \\
SpikeFlat-KL (Zero-$V, r=384$)$^*$ & 207 & 1 & 3.0747 & 3.0988 & 3.0419 (0.0120) & 2.72$\times$ / 579 & 0/0/0 \\
SpikeFlat-KL (Zero-$V, r=384$)$^*$ & 208 & 1 & 3.0712 & 3.0959 & 3.0393 (0.0121) & 2.72$\times$ / 579 & 0/0/0 \\
Dense Coupled KL-Shampoo (warmup 400)$^*$ & 206 & 1 & 3.0674 & 3.0910 & 3.0363 (0.0121) & 9.08$\times$ / 1908 & 0/0/0 \\
Dense Coupled KL-Shampoo (warmup 400)$^*$ & 207 & 1 & 3.0690 & 3.0923 & 3.0369 (0.0120) & 9.08$\times$ / 1908 & 0/0/0 \\
Dense Coupled KL-Shampoo (warmup 400)$^*$ & 208 & 1 & 3.0661 & 3.0895 & 3.0335 (0.0121) & 9.08$\times$ / 1908 & 0/0/0 \\
SpikeFlat-KL (Fact.-$V, r=192$, warmup 400)$^*$ & 206 & 1 & 3.0808 & 3.1059 & 3.0479 (0.0120) & 1.93$\times$ / 387 & 0/0/0 \\
SpikeFlat-KL (Fact.-$V, r=192$, warmup 400)$^*$ & 207 & 1 & 3.0794 & 3.1043 & 3.0474 (0.0120) & 1.93$\times$ / 387 & 0/0/0 \\
SpikeFlat-KL (Fact.-$V, r=192$, warmup 400)$^*$ & 208 & 1 & 3.0812 & 3.1055 & 3.0488 (0.0120) & 1.93$\times$ / 387 & 0/0/0 \\
\bottomrule
\end{tabularx}
\end{table}

\begin{table}[t]
\centering
\scriptsize
\setlength{\tabcolsep}{2.6pt}
\renewcommand{\arraystretch}{1.08}
\caption{\textbf{Per-seed results, 417M FineWeb-Edu (including archived variants).} FQ Dev CE: mean dev CE over the final training quarter; WS: number of GPUs; Repairs: rejected panel updates / Householder QR fallbacks / sketch fallbacks. Every run recorded zero compiler graph breaks. Archived rows ($^*$) record earlier dual-cap ($w=256$) Dense-$V$ runs omitted from \Cref{tab:417m}.}
\label{tab:per_seed_417m}
\begin{tabularx}{\linewidth}{@{}>{\raggedright\arraybackslash}Xccccccc@{}}
\toprule
Optimizer & Seed & WS & \shortstack{Dev\\CE} & \shortstack{FQ Dev\\CE} & \shortstack{Held-Out CE\\(eval SE)} & \shortstack{State\\$\times P_{\mathrm{mat}}$ / MiB} & Repairs \\
\midrule
AdamW (FP32) & 206 & 1 & 2.8554 & 2.8770 & 2.8226 (0.0129) & 2.00$\times$ / 2592 & 0/0/0 \\
AdamW (FP32) & 207 & 1 & 2.8551 & 2.8760 & 2.8211 (0.0128) & 2.00$\times$ / 2592 & 0/0/0 \\
2-sided SOAP (FP32, $1.8\mathrm{e}{-3}$) & 206 & 1 & 2.8133 & 2.8445 & 2.7808 (0.0129) & 7.39$\times$ / 9576 & 0/0/0 \\
2-sided SOAP (FP32, $1.8\mathrm{e}{-3}$) & 207 & 1 & 2.8124 & 2.8428 & 2.7794 (0.0128) & 7.39$\times$ / 9576 & 0/0/0 \\
2-sided SOAP (FP32, $2.5\mathrm{e}{-3}$) & 206 & 1 & 2.8097 & 2.8445 & 2.7764 (0.0127) & 7.39$\times$ / 9576 & 0/0/0 \\
2-sided SOAP (FP32, $2.5\mathrm{e}{-3}$) & 207 & 2 & 2.8096 & 2.8440 & 2.7775 (0.0127) & 7.39$\times$ / 9576 & 0/0/0 \\
1-sided SOAP & 206 & 1 & 2.8085 & 2.8384 & 2.7760 (0.0129) & 3.83$\times$ / 3078 & 0/6/0 \\
1-sided SOAP & 207 & 1 & 2.8052 & 2.8341 & 2.7716 (0.0128) & 3.83$\times$ / 3078 & 0/4/0 \\
1-sided ProcrustesSOAP & 206 & 2 & 2.8112 & 2.8407 & 2.7782 (0.0129) & 3.83$\times$ / 3078 & 68/22/0 \\
1-sided ProcrustesSOAP & 207 & 2 & 2.8072 & 2.8361 & 2.7748 (0.0128) & 3.83$\times$ / 3078 & 47/20/0 \\
CoreRes-SOAP (hybrid, $r=384$) & 206 & 8 & 2.8134 & 2.8447 & 2.7803 (0.0129) & 4.32$\times$ / 3510 & 0/2/0 \\
CoreRes-SOAP (hybrid, $r=384$) & 207 & 1 & 2.8124 & 2.8429 & 2.7794 (0.0128) & 4.32$\times$ / 3510 & 0/8/0 \\
Dense Coupled KL-Shampoo ($0.9\mathrm{e}{-3}$) & 206 & 1 & 2.7990 & 2.8231 & 2.7653 (0.0131) & 9.08$\times$ / 7632 & 0/0/0 \\
Dense Coupled KL-Shampoo ($0.9\mathrm{e}{-3}$) & 207 & 1 & 2.7968 & 2.8207 & 2.7643 (0.0130) & 9.08$\times$ / 7632 & 0/2/0 \\
Dense Coupled KL-Shampoo ($1.3\mathrm{e}{-3}$) & 206 & 1 & 2.8000 & 2.8275 & 2.7671 (0.0130) & 9.08$\times$ / 7632 & 0/1/0 \\
Dense Coupled KL-Shampoo ($1.3\mathrm{e}{-3}$) & 207 & 1 & 2.7983 & 2.8254 & 2.7649 (0.0129) & 9.08$\times$ / 7632 & 0/2/0 \\
Dense Coupled KL-Shampoo ($1.8\mathrm{e}{-3}$) & 206 & 1 & 2.8031 & 2.8349 & 2.7705 (0.0129) & 9.08$\times$ / 7632 & 0/2/0 \\
Dense Coupled KL-Shampoo ($1.8\mathrm{e}{-3}$) & 207 & 1 & 2.7990 & 2.8298 & 2.7667 (0.0128) & 9.08$\times$ / 7632 & 0/8/0 \\
Dense Coupled KL-Shampoo ($2.5\mathrm{e}{-3}$) & 206 & 1 & 2.8051 & 2.8404 & 2.7721 (0.0128) & 9.08$\times$ / 7632 & 0/12/0 \\
Dense Coupled KL-Shampoo ($2.5\mathrm{e}{-3}$) & 207 & 1 & 2.8046 & 2.8388 & 2.7722 (0.0127) & 9.08$\times$ / 7632 & 0/18/0 \\
1-sided Coupled KL-Shampoo ($1.3\mathrm{e}{-3}$) & 206 & 2 & 2.8036 & 2.8313 & 2.7701 (0.0131) & 3.75$\times$ / 3024 & 0/3/0 \\
1-sided Coupled KL-Shampoo ($1.3\mathrm{e}{-3}$) & 207 & 2 & 2.7981 & 2.8252 & 2.7651 (0.0129) & 3.75$\times$ / 3024 & 0/3/0 \\
1-sided Coupled KL-Shampoo & 206 & 2 & 2.7981 & 2.8296 & 2.7648 (0.0129) & 3.75$\times$ / 3024 & 0/3/0 \\
1-sided Coupled KL-Shampoo & 207 & 2 & 2.7968 & 2.8271 & 2.7647 (0.0128) & 3.75$\times$ / 3024 & 0/1/0 \\
1-sided Coupled KL-Shampoo ($2.5\mathrm{e}{-3}$) & 206 & 2 & 2.8049 & 2.8396 & 2.7723 (0.0128) & 3.75$\times$ / 3024 & 0/0/0 \\
1-sided Coupled KL-Shampoo ($2.5\mathrm{e}{-3}$) & 207 & 2 & 2.8031 & 2.8372 & 2.7701 (0.0127) & 3.75$\times$ / 3024 & 0/0/0 \\
SpikeFlat-KL (Fact.-$V, r=384$) & 206 & 1 & 2.8113 & 2.8411 & 2.7796 (0.0129) & 1.86$\times$ / 1483 & 0/0/0 \\
SpikeFlat-KL (Fact.-$V, r=384$) & 207 & 1 & 2.8118 & 2.8412 & 2.7781 (0.0128) & 1.86$\times$ / 1483 & 0/0/0 \\
SpikeFlat-KL (Fact.-$V, r=256$) & 206 & 1 & 2.8166 & 2.8466 & 2.7835 (0.0129) & 1.59$\times$ / 1227 & 0/0/0 \\
SpikeFlat-KL (Fact.-$V, r=256$) & 207 & 1 & 2.8149 & 2.8442 & 2.7813 (0.0128) & 1.59$\times$ / 1227 & 0/0/0 \\
\midrule
SpikeFlat-KL (Dense-$V, r=384, w=256$)$^*$ & 206 & 1 & 2.8137 & 2.8433 & 2.7803 (0.0129) & 2.75$\times$ / 2022 & 0/0/0 \\
SpikeFlat-KL (Dense-$V, r=384, w=256$)$^*$ & 207 & 1 & 2.8118 & 2.8406 & 2.7793 (0.0128) & 2.75$\times$ / 2022 & 0/0/0 \\
SpikeFlat-KL (Dense-$V, r=768, w=256$)$^*$ & 206 & 4 & 2.8096 & 2.8392 & 2.7766 (0.0129) & 3.21$\times$ / 2468 & 0/0/0 \\
SpikeFlat-KL (Dense-$V, r=768, w=256$)$^*$ & 207 & 4 & 2.8087 & 2.8378 & 2.7757 (0.0128) & 3.21$\times$ / 2468 & 0/0/0 \\
\bottomrule
\end{tabularx}
\end{table}